\documentclass[10pt,twocolumn,letterpaper]{article}
\usepackage[letterpaper,textwidth=6.875in,textheight=8.875in,top=1in]{geometry}
\usepackage{times,xspace,graphicx,amssymb,booktabs}
\usepackage[dvipsnames]{xcolor}
\usepackage[numbers,sort&compress]{natbib}
\usepackage[format=plain,labelformat=simple,labelsep=period,font=small]{caption}
\usepackage[font=footnotesize,skip=3pt,subrefformat=parens]{subcaption}
\usepackage[hyphens]{url}
\usepackage[shortlabels,inline]{enumitem}
\setlist{noitemsep,topsep=0pt}
\usepackage[utf8]{inputenc}
\usepackage[T1]{fontenc}
\usepackage{microtype}
\usepackage{mathtools}
\usepackage{multirow}
\usepackage{adjustbox}
\usepackage{array}

\usepackage{amsmath,amsfonts,bm}

\def\eqref#1{equation~\ref{#1}}

\def\1{\bm{1}}

\DeclareMathAlphabet{\mathsfit}{\encodingdefault}{\sfdefault}{m}{sl}
\SetMathAlphabet{\mathsfit}{bold}{\encodingdefault}{\sfdefault}{bx}{n}

\def\method{CUAnything}

\definecolor{linkblue}{rgb}{0.21,0.49,0.74}
\usepackage[pagebackref,breaklinks,colorlinks,allcolors=linkblue]{hyperref}
\usepackage[capitalize]{cleveref}
\crefname{section}{Sec.}{Secs.}
\Crefname{section}{Section}{Sections}
\Crefname{table}{Table}{Tables}
\crefname{table}{Tab.}{Tabs.}
\hypersetup{
  pdftitle={CUAnything: Turning Programmatic Workflows into Computer-Use Environments},
  pdfauthor={Yuchen Wang, Xiaoying Xing, Tianyu Liu, Kunyu Shi},
  pdfsubject={},
  pdfkeywords={}
}

\setlist[itemize]{leftmargin=*}
\setlist[enumerate]{leftmargin=*}

\providecommand{\osim}{AutomationBench-GUI}
\providecommand{\oqa}{OfficeQA-GUI}

\providecommand{\cmd}[1]{\texttt{#1}}

\title{CUAnything: Turning Programmatic Workflows\\into Computer-Use Environments}
\author{Yuchen Wang \qquad Xiaoying Xing \qquad Tianyu Liu \qquad Kunyu Shi\\Alibaba Group}
\date{}

\AddToHook{cmd/@maketitle/after}{%
  \par\noindent
  \begin{minipage}{\textwidth}
    \captionsetup{type=figure}
    \centering
    \setlength{\tabcolsep}{2pt}
    \begin{tabular}{@{}ccc@{}}
      \footnotesize (a) Step 1: operation cards &
      \footnotesize (b) Step 28: filled form &
      \footnotesize (c) Step 29: read the result \\[1pt]
      \includegraphics[width=0.275\textwidth]{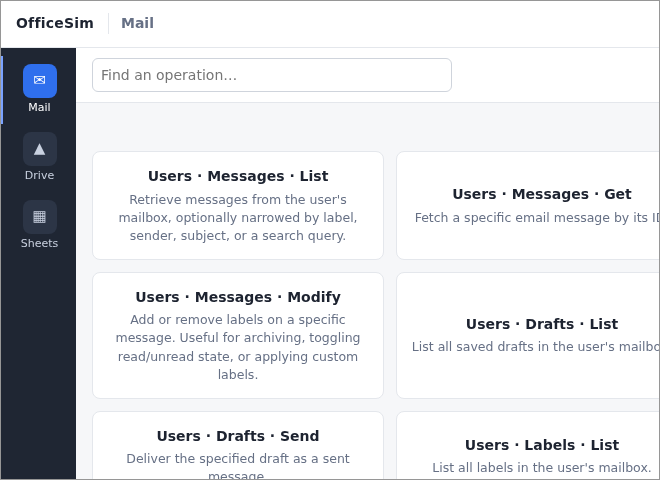} &
      \includegraphics[width=0.275\textwidth]{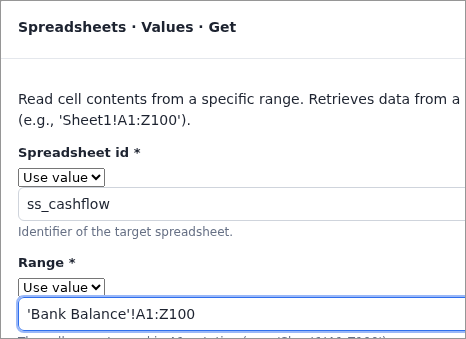} &
      \includegraphics[width=0.275\textwidth]{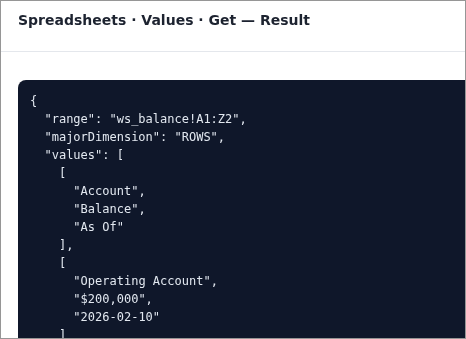} \\[4pt]
      \footnotesize (d) Step 104: select the encoded body &
      \footnotesize (e) Step 122: paste into a send form &
      \footnotesize (f) Step 130: retrieve the sent message \\[1pt]
      \includegraphics[width=0.275\textwidth]{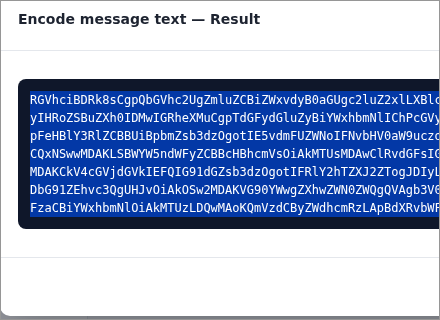} &
      \includegraphics[width=0.275\textwidth]{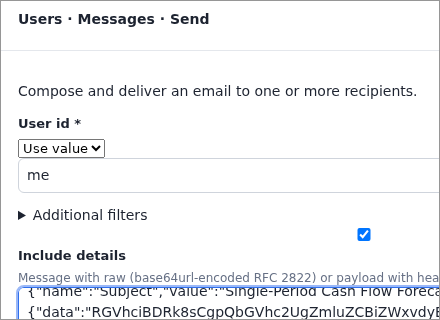} &
      \includegraphics[width=0.275\textwidth]{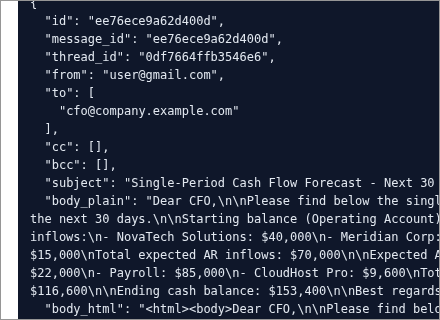}
    \end{tabular}
    \caption{\textbf{A business workflow completed through the GUI.}
    DeepSeek V4.1 Flash reads spreadsheet values, prepares an e-mail, and
    retrieves the sent message through the REST workbench. On \texttt{finance-4035},
    all 11 source assertions pass in 133 steps.}
    \label{fig:rest-episode}
  \end{minipage}\par
  \vspace{0.5\baselineskip}
}

\begin{document}
\maketitle

\begin{abstract}
Programmatic benchmarks provide executable tasks for agents that use APIs or structured tools. Evaluating screenshot-based agents on these tasks requires graphical interfaces that preserve their original success criteria.
We introduce \method{}, a pipeline that builds reusable graphical workbenches from source state and operation metadata for computer-use evaluation and data collection.
A semantic contract specifies which operations, state transitions, and visible evidence each interface must preserve.
Agents observe screenshots and act through mouse and keyboard inputs. Source graders score the resulting state or submitted answer.
We instantiate the pipeline on 600 AutomationBench workflows and 246 OfficeQA questions and check alignment through replay and source grading.
In a paired comparison on the 600 AutomationBench workflows, DeepSeek V4.1 Flash completes 56.17\% of tasks through the API and 9.17\% through the GUI under the evaluated configurations.
Increasing the GUI step budget improves partial progress, while many workflows remain incomplete.
\end{abstract}

\section{Introduction}
\label{sec:introduction}

Programmatic workflow benchmarks provide a rich collection of executable tasks in which agents act through APIs or structured tool calls. AutomationBench and AppWorld, for example, evaluate whether agents can coordinate operations across applications and meet verifiable objectives~\citep{automationbench2026,trivedi2024appworld}. Comparable resources for screenshot-based computer use remain limited. Benchmarks such as OSWorld, WorkArena++, and TheAgentCompany evaluate computer use in real applications or simulated workplaces~\citep{xie2024osworld,boisvert2024workarenapp,xu2024theagentcompany}, and OSWorld~2.0 extends this approach to long-horizon workflows across desktop applications and self-hosted services~\citep{yuan2026osworld2}. Building these environments, authoring tasks, and validating outcomes require manual effort, which makes it costly to expand benchmark coverage and collect interaction data.

We focus on \emph{co-work tasks}: multi-step productivity workflows with a concrete objective and a verifiable outcome. Existing programmatic benchmarks already specify the work an agent must perform, the state it starts from, and how success is measured. These assets can support graphical computer use if the new interface exposes the evidence and operations the task requires. For example, a support-ticket update can require finding the correct customer record, checking the refund policy, and verifying that an edit was saved. The graphical interface changes how the agent finds information and invokes the operation while retaining the underlying workflow requirements.

We introduce \textbf{\method{}}, a pipeline that converts existing programmatic workflow tasks into graphical environments for computer-use evaluation and data collection. The pipeline derives application specifications from source state schemas and typed tool signatures, or from REST endpoint schemas. Reusable components render the specifications as record views, specialized layouts, or operation forms, depending on the backend. The workbench executes submitted operations through the source backend. An agent observes screenshots and acts through mouse and keyboard inputs, and the source grader checks the resulting state against the original success criteria.

To preserve the source task, we specify a semantic contract for operation reachability, state transitions, and visible evidence. This contract requires the interface to make task-relevant source information and actions available while preserving the effects and constraints of those actions. For the REST configuration, we use 4,744 recorded source calls as the reference. We compare responses and state changes for the 4,341 calls that can be replayed through a form and compare source-grader scores across call sequences (\cref{sec:method:instances}).

\method{} makes three contributions.
\begin{itemize}
    \item A construction pipeline that uses source state and operation metadata to build reusable graphical views backed by executable operations.
    \item A semantic contract that specifies what a graphical translation must preserve, with replay and source-grader checks for backend alignment.
    \item Two instantiations with source-task evaluation. \osim{} reuses 600 AutomationBench tasks across sales, marketing, operations, support, finance, and HR~\citep{automationbench}. \oqa{} adapts 246 OfficeQA corpus questions through a dedicated library interface and uses the source answer scorer~\citep{officeqa,opsahl2026officeqapro}.
\end{itemize}

\section{Related Work}
\label{sec:\method{}_related_work}

\paragraph{Programmatic workflow benchmarks.}
AutomationBench tests cross-application workflows through REST APIs~\citep{automationbench2026,automationbench}. AppWorld measures state changes across simulated applications, $\tau$-bench couples tool use with user interaction and policy compliance, and Business Arena uses tools exposed through MCP in a market simulation~\citep{trivedi2024appworld,yao2025tau,pan2026businessarena}. Terminal-Bench evaluates command-line workflows~\citep{terminalbench2026,terminalbench2026v4}. SWE-bench tests repository changes, and SWE-agent and OpenHands provide interfaces for software engineering agents~\citep{swebench2023,yang2024sweagent,wang2024openhands}. These benchmarks illustrate the range of work that agents can carry out through programmatic interfaces. We reuse task states, executable operations, and grading from AutomationBench to construct a graphical workbench. For document reasoning, OfficeQA and OfficeQA Pro provide questions and verifiable answers~\citep{officeqa,opsahl2026officeqapro}. \oqa{} makes the OfficeQA corpus accessible through a dedicated graphical library and uses the source answer scorer.

\paragraph{Computer-use benchmarks.}
WebArena, VisualWebArena, and REAL provide reproducible web environments~\citep{zhou2023webarena,koh2024visualwebarena,garg2025real}. WorkArena and WorkArena++ focus on ServiceNow workflows, TheAgentCompany combines browser and code access, and FrontierCUA tests screenshot-based enterprise workflows~\citep{drouin2024workarena,boisvert2024workarenapp,xu2024theagentcompany,frontiercua2026}. OSWorld and OSWorld-Verified evaluate real applications, while Windows Agent Arena and AndroidWorld cover Windows and mobile environments~\citep{xie2024osworld,xlang2025osworldverified,bonatti2024windowsagentarena,rawles2024androidworld}. OSWorld-Science and CutVerse target scientific and media workflows, and CUA-Speedrun compares performance, time, and cost~\citep{dai2026osworldscience,hu2026cutverse,aggarwal2026cuaspeedrun}. OSWorld~2.0 and OSWorkerBench construct long-horizon workflows with prepared states and executable evaluators~\citep{yuan2026osworld2,osworld2026v21,ding2026uimate}. \method{} starts from tasks already defined and executable in a source benchmark and builds graphical access to their underlying operations. We separate fidelity to the source task from correspondence with real application interfaces (\cref{sec:method:realism}).

\paragraph{Interaction interfaces and agent models.}
MCPWorld evaluates GUI, API, and hybrid agents on shared tasks in white-box applications~\citep{yan2025mcpworld}. OSWorld-MCP adds curated MCP tools to existing computer-use tasks, and ASIL exposes structured observations and semantic actions~\citep{jia2025osworldmcp,xie2026asil}. \method{} builds graphical interfaces for tasks that already have programmatic interfaces, retaining their initial states and graders for comparisons across interfaces. On the agent side, Occamy-1.0 uses execution-grounded post-training to develop co-work capabilities across tool use, coding, and file manipulation~\citep{chen2026occamy}. Agent~S studies hierarchical planning for computer use, and UI-TARS, OpenCUA, and UI-TARS-2 develop visual action models and training infrastructure~\citep{agashe2024agents,qin2025uitars,wang2025opencua,wang2025uitars2}.

\section{Methods}
\label{sec:method}

\begin{figure*}[t]
  \centering
  \includegraphics[width=\textwidth]{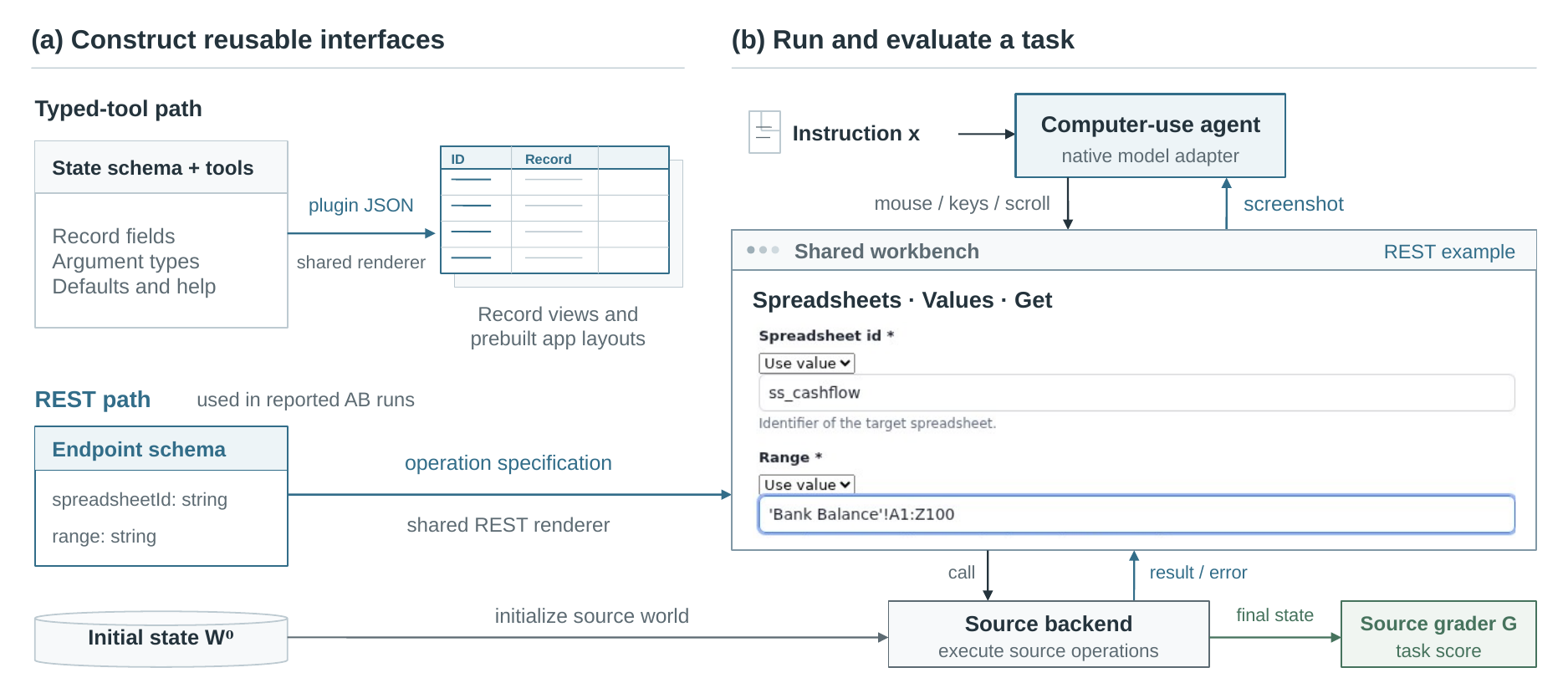}
  \caption{\textbf{\method{} construction and evaluation pipeline.}
  (a) The two AutomationBench paths turn source metadata into reusable
  record views or REST operation forms through shared renderers.
  (b) The evaluated REST configuration is illustrated by a real field crop
  from \texttt{finance-4035}. A screenshot-based agent invokes operations
  through the GUI; the initialized source backend executes them, and the
  source grader evaluates the final task state. OfficeQA uses a dedicated
  library view (\cref{sec:method:corpus}).}
  \label{fig:overview}
\end{figure*}

\method{} turns programmatic workflow tasks into computer-use tasks by
reusing their instructions, initial states, operations, and graders
(\cref{fig:overview}). It derives application specifications from source
state and operation metadata and renders them with reusable components
in a shared workbench. During an episode, the agent observes screenshots
and acts through mouse and keyboard inputs. The source backend executes
operations, and the source grader checks the resulting business state or
submitted answer.

\subsection{Constructing the workbench}
\label{sec:method:compile}

The workbench separates application specifications from the view
components that render them. For AutomationBench-GUI, the task's
backend contract selects one of two paths. Both assemble the
task-relevant applications in the shared workspace.

\paragraph{State schemas and typed tools.}
The typed-tool path generates a JSON plugin specification from the
source state model and tool functions. State-model fields define record
collections. Function signatures, type annotations, defaults, and
documentation define operation fields, required arguments, choices,
and help text. The specification can customize display columns, labels,
operation visibility, and record-page actions. A shared renderer builds
record tables, detail pages, and forms from the specification.

Of the 48 applications in the AutomationBench plugin inventory, 42 use
the generic renderer. Gmail, Slack, Google Sheets, Google Drive,
Google Calendar, and Salesforce use six prebuilt views that organize
navigation around application workflows and reuse the generated
specifications and shared forms. This path uses the \texttt{workflow-v3}
backend and the \texttt{visible-state-v3} observation profile, which
includes row and sheet inspection and saved-change receipts.

\paragraph{REST schemas and operation forms.}
The REST path derives operation specifications from REST endpoint
schemas using compatibility rules for endpoint metadata. The schemas
supply field types, required flags, defaults, choices, and descriptions.
A shared renderer presents searchable operation cards and parameter
forms, with text fields for request bodies. Submitting a form invokes
the upstream \cmd{api\_fetch} call. The result panel and operation
history display its values and errors. Direct state inspection and
state-difference receipts remain unavailable in this configuration.

All reported AutomationBench-GUI runs use the REST renderer with the
\texttt{automationbench-rest-1.0.6} backend and
\texttt{native-rest-results-v1} observation profile. Each task-selected
service uses this renderer. \Cref{fig:rest-episode} shows the resulting
interface in an evaluated episode.

\paragraph{Construction footprint.}
The REST path generates forms for 758 endpoints and 1,146 parameters
from 47 interface descriptions. It includes 28 manually supplemented
operations and 87 lines of service-specific code (23\% of the REST
implementation), with no handwritten service interfaces.
Supplementary Sec.~S6 reports the construction footprint of all three paths.

\paragraph{OfficeQA-GUI.}
\label{sec:method:corpus}
OfficeQA-GUI uses a dedicated Treasury Library view and task builder.
Agents search a SQLite full-text index of 697 Treasury Bulletin issues,
read the documents, and submit answers through a GUI form. The official
scorer grades the submission, and only the evaluator can access the
answer keys.

\subsection{A semantic contract for workflow compilation}
\label{sec:method:semantic-contract}

The semantic contract specifies which operations, state changes, and
evidence the workbench must preserve as it changes how agents interact
with a task. Write a source task as $(x_i,W_i^0,\mathcal T_i,G_i)$, where
$x_i$ is the instruction, $W_i^0$ the initial business state,
$\mathcal T_i$ the available operations, and $G_i$ the terminal grader.
For corpus QA, the state includes the read-only corpus and the submitted
answer register. A source operation maps state and arguments to a new
state and a result:
\begin{equation}
  F_\tau(W,\theta)=(W',r).
  \label{eq:source-transition}
\end{equation}
Here $W$ includes business state and any protocol state that affects
later calls. The result $r$ may be a read result, a write receipt, or an
error. Any partial writes before an error are part of $W'$.

A workbench configuration is $z=(\widehat W,s)$, where $\widehat W$
contains the implemented business state and $s$ contains presentation state,
such as the active application, scroll position, and unsubmitted fields.
The projection $p(z)$ recovers the state used by source operations and
grading and may discard purely presentational fields. A physical input
$u$ induces a transition
$H(z,u)$, extended to a finite input sequence $a$ as $H^*(z,a)$.

\paragraph{Reachability and commuting transitions.}
From every reachable stable configuration $z$ at an operation boundary,
each legal source call $(\tau,\theta)$ from $W=p(z)$ must be executable
through a finite input sequence $a$. The resulting configuration $z'$
must satisfy
\begin{equation}
 \begin{aligned}
   z'&=H^*(z,a),\\
   p(z')&=\operatorname{state}\!\left(F_\tau(p(z),\theta)\right).
 \end{aligned}
 \label{eq:commuting-compilation}
\end{equation}
Presentation-only navigation and editing leave $p(z)$ unchanged.
If reaching a control performs business reads or writes, the source
trace must include those operations. Conversely, every permitted business
transition through the GUI must correspond to a legal source operation
with matching arguments and side effects. This preserves source defaults,
validation, and types, including empty strings and identifiers with
leading zeros.

\paragraph{Evidence preservation.}
The interface must also show the facts an agent needs to solve the task.
An evidence map $E_i$ specifies these facts independently of the model's
outcome. The agent must be able to reach the visible result $\widehat r$
through finite GUI navigation, and the result must satisfy
\begin{equation}
  E_i(\widehat r)=E_i(r).
  \label{eq:evidence-preservation}
\end{equation}
The interface may use tables, pagination, or receipts to present the
same facts. Displayed data must come from permitted source operations
or declared public metadata. The interface may supply layout and
navigation hints, while hidden assertions, answer keys, and grader
feedback remain unavailable. Whole-record views and state-difference
receipts need a separate check against what the source interface exposes.

\paragraph{Conditional trace preservation.}
Assume the initial states agree, operations are deterministic, and no
uncoupled external events intervene. If reachability, transition
commutation, and evidence preservation hold throughout the reachable
states, every finite legal source trace has a GUI realization with the
same projected operation-boundary states and task evidence. Conversely,
every finite completed GUI trace projects to a legal source trace after
presentation-only steps are removed. Thus, for corresponding final states,
\begin{equation}
  G_i\!\left(p(z_T)\right)=G_i(W_T).
  \label{eq:grader-preservation}
\end{equation}
Induction starts from the shared initial state. At each committed
operation, reachability supplies the next GUI input sequence, transition
commutation gives the same state, and evidence preservation gives the same
task facts. In the reverse direction, the matching source operations
recover the source trace. This result depends on the three conditions
above. Model success, interaction length, latency, and cost require
separate measurements. Paired API--GUI comparisons use matched tasks and
explicit model and harness settings.

\paragraph{Replay checks.}
For a finite set of $M$ reference cases, each case fixes an initial state,
a legal source call, and a GUI replay intended to realize that call.
Let $v_j$ indicate a completed replay and $d_j$ indicate agreement of
its projected final state and task evidence with the source execution.
We distinguish replay completion from end-to-end agreement:
\begin{equation}
 C_{\mathrm{replay}}=\frac{1}{M}\sum_{j=1}^{M}v_j,
 \qquad
 A_{\mathrm{replay}}=\frac{1}{M}\sum_{j=1}^{M}v_jd_j.
 \label{eq:replay-agreement}
\end{equation}
Both metrics use all reference cases, so a case with an unreachable
control counts against both. State checks include collateral business
changes, and evidence checks include read results and errors. Useful
cases cover required and optional fields, empty values, identifiers,
failed writes, and multi-application sequences. These metrics describe
agreement on the chosen reference cases.

\subsection{Application realism beyond semantic fidelity}
\label{sec:method:realism}
Schemas specify fields and types. Interface design determines how an
agent finds a record, moves between views, and verifies an edit. In the
typed-tool path, reusable views follow familiar patterns such as inbox,
thread, and reply for mail, search and editing for customer records, and
row and sheet inspection for spreadsheets. Each view serves multiple
tasks and leaves the agent to find a solution path. Assessing realism
requires checking visible records, search results, and receipts against
the reference application and checking that navigation and validation
retain the dependencies the workflow requires.

\subsection{Screenshot-based agent execution}
\label{sec:method:obs-act}
The OSWorld-based runs connect the model-specific OSWorld~2.1 agents
\citep{yuan2026osworld2,osworld2026v21} to the workbench through the reset, predict, and step loop
\citep{xie2024osworld}. These agents observe $1920\times1080$ screenshots.
In AutomationBench-GUI, they receive the original task instructions
and system prompt, without its sentence on a ${\sim}$50-turn budget,
together with their native prompt and a workspace description. They act through the Responses-API \cmd{computer} tool for GPT-6.1 Sol
and GPT-6 Astra, the Gemini computer-use tool for Gemini 4 Argon, or the
Qwen loop's \cmd{computer\_use} function for DeepSeek V4.1 Flash, Kimi K3,
and Qwen3.8 Max. The adapted harness runs the workbench and reports
scores for AutomationBench-GUI and OfficeQA-GUI.

\paragraph{Action execution.}
The host translates model actions into pointer, scroll, key, or text
input RPCs at screenshot pixel coordinates. It rescales predictions on
a 0--1000 grid to the screenshot, types text literally, and maps each
scroll notch to 100 CSS pixels. It rejects invalid actions and returns
the error to the model. The browser broker permits pointer input and
editing or navigation keys and blocks developer tools, the address bar,
context menus, and browser or system shortcuts.

\paragraph{History and trajectory collection.}
Each agent uses its native history policy. The harness records screenshots,
model responses, and executed inputs along with the episode's grader
result. These records link what the agent observed to what it did and how
the task ended.
An episode retains the source task, initial-state version, agent
configuration, and final score alongside this interaction sequence.
Screenshots document the available evidence, while the input log
identifies executed actions. These records support inspection of
successful and partial attempts against their source outcomes.

\paragraph{Isolation.}
The agent runs under an unprivileged UID with isolated mounts and can
request only screenshots or physical inputs. Task files, application APIs,
results outside the GUI, and scoring information remain inaccessible.
The trusted browser broker owns the page, holds the run's GUI
credentials, and writes root-owned input logs. The GUI server keeps its
own run credentials, while scoring and administration use a separate
loopback port and management credentials. The model tunnel permits
traffic only to the specified endpoint.

Direct GUI requests return HTTP 403, including requests with forged
cookies, headers, or \cmd{trusted:true} events. The broker exposes no
DOM, selector, script-execution, or URL-navigation interface. Pop-ups,
downloads, and service workers are disabled. Strict-GUI scoring checks
protected boundaries, input logs, and action provenance. It uses browser
event origin as a diagnostic signal and assigns zero credit to episodes
that violate the GUI-only boundary. The setup protects evaluation integrity
in this setting. Hardening for multitenant use is outside its scope.

\subsection{Task sets and evaluation rules}
\label{sec:method:instances}
\paragraph{AutomationBench-GUI.}
AutomationBench-GUI reuses the task instructions, initial states, and
assertion grader from AutomationBench~1.0.6 at commit \texttt{6d210543}.
Its graphical interface, tool visibility, and agent harness define the
new evaluation setting. It contains 600 scored tasks, with 100 each in
sales, marketing, operations, support, finance, and HR, plus 200 unscored
practice tasks.

A renamed variant consistently changes personal names, email addresses,
and record identifiers. All 800 task instances in this variant passed initial-state
assertion checks, and three known solutions replayed successfully after
translation. These checks cover the initial states and the three
solutions. We track original and renamed runs separately.

\paragraph{OfficeQA-GUI.}
The second task set contains all 246 questions from
\nolinkurl{databricks/officeqa}, including 133 Pro questions. We report the
official scorer's exact setting (tolerance zero).

\begin{table}[t]
  \centering
  \small
  \setlength{\tabcolsep}{4pt}
  \begin{tabular}{@{}lrl@{}}
    \toprule
    Instantiation & Tasks & Evaluated outcome \\
    \midrule
    AutomationBench-GUI & 600 & State assertions \\
    OfficeQA-GUI & 246 & Submitted answer \\
    \bottomrule
  \end{tabular}
  \caption{\textbf{Task sets instantiated in \method{}.}
  Practice tasks are excluded. Evaluation coverage is reported separately
  for each run and variant.}
  \label{tab:instances}
\end{table}

\paragraph{Form-level replay agreement.}
The reference set for the evaluated REST configuration contains 4,744
calls recorded by AutomationBench's native tool-calling runner with
DeepSeek V4.1 Flash on 60 original tasks, ten per domain. It covers 141
operations across 26 applications. We compared each realizable form call
with its source counterpart from the same pre-call state. The 4,025
successful calls and 316 source error responses agreed in response and
state under the comparison rule for observed source nondeterminism.
The remaining 403 calls had no realizable form; all of them had also
failed in the recorded source run. Sequential form and
source replays produced identical grader scores on all 60 tasks. The
source replay also reproduced the score from the original recorded run
on 55 of the 60 tasks. Supplementary Sec.~S2 describes the comparison
rule and the handling of unrealizable calls. The replay covers form
serialization and backend execution.
Browser replay using recorded API arguments reproduced source scores on
all 48 sampled tasks. Including a separate replay, it also reproduced
the API scores on all 21 tasks that DeepSeek solved through the API and
that none of the Sol, Astra, Gemini, and DeepSeek GUI runs solved
(Supplementary Sec.~S4).

\paragraph{Scoring and completion.}
The AutomationBench~1.0.6 grader excludes unscored assertions and
assertions that hold both initially and at the end. It counts assertions
that the agent breaks as failures and uses explicitly scored checks for
tasks whose goal is to leave the world unchanged. A no-action agent
scores zero on all 600 tasks. The task score $s_i$ is the fraction of
scored assertions that pass. Full success ($h_i=1$) requires every
scored assertion to pass ($s_i=1$). For OfficeQA-GUI, $s_i=h_i$ is the
official exact-match indicator. The agent's completion statement has no
effect on either score. All reported GUI episodes passed the GUI-only checks.

An episode counts as a completed attempt when it terminates normally or
reaches its budget, even if its score is zero. Unrecovered agent, provider,
scorer, or harness errors invalidate the attempt. We may retry invalid
attempts and retain accepted results. Supplementary Sec.~S3 distinguishes
episode recovery, action-error feedback, and model-request retries.

\subsection{Run configuration and provenance}
\label{sec:method:runs}
Each run tag fixes the source and task hashes, scorer version, model
revision, budgets, action protocol, backend, and observation profile.
A change to any field requires a new tag. An episode ends when the
agent stops, its native stopping rule fires, or it reaches the step limit.
Supplementary Tab.~S1
lists the adapter, reasoning effort, history policy, output cap, and
step limit for each GUI entry of \cref{tab:main-results}.

Coverage uses the full set of 600 or 246 tasks as its denominator. We
report missing valid attempts, infrastructure failures, and practice
tasks separately. Paired original--renamed comparisons use only tasks
completed in both variants. We keep different protocols and backend
contracts separate and resume a run under its original tag until all
intended tasks have valid results.

\section{Experiments}
\label{sec:results}

We evaluate whether screenshot-based agents can complete tasks in the
two graphical environments produced by \method{}. The source graders
measure end-to-end task outcomes, and the public AutomationBench tasks
provide a common basis for examining API and GUI performance.

\begin{table}[t]
  \centering
  \small
  \setlength{\tabcolsep}{4pt}
  \begin{adjustbox}{max width=\columnwidth}
  \begin{tabular}{@{}lrrrc@{}}
    \toprule
    & \multicolumn{3}{c}{AutomationBench}
    & OfficeQA (246) \\
    \cmidrule(lr){2-4}\cmidrule(l){5-5}
    & API & \multicolumn{2}{c}{GUI (600)} & GUI \\
    \cmidrule(lr){2-2}\cmidrule(lr){3-4}\cmidrule(l){5-5}
    Model & Full & Full & Partial & Exact \\
    \midrule
    Qwen3.8 Max & 43.50 & 35.50 & 59.77 & 58.54 \\
    Kimi K3 & 46.67 & 40.67 & 59.56 & 66.67 \\
    GPT-6.1 Sol & 49.3 & 55.83 & 83.23 & 73.58 \\
    GPT-6 Astra & 52.0$^a$ & 54.83 & 83.74 & 73.17 \\
    Gemini 4 Argon & --- & 65.50 & 91.08 & 78.05 \\
    DeepSeek V4.1 Flash & 56.17$^b$ & 9.17 & 29.62 & 60.16 \\
    \bottomrule
  \end{tabular}
  \end{adjustbox}
  \caption{\textbf{\method{} results and API references.}
  All scores are percentages. GUI Full and Partial follow \cref{eq:outcome-metrics}.
  The Qwen, Kimi, Sol, and DeepSeek API results use the 600 public tasks
  from AutomationBench~1.0.6. They come from our programmatic-agent
  evaluation of Qwen~\citep{chen2026occamy}, published scores for
  Kimi~\citep{zapier2026publicscores} and Sol~\citep{baidu2026ernie55flash},
  and our DeepSeek run$^b$.
  $^a$Xiaomi reports Astra's 52.0 without specifying the task
  count~\citep{xiaomi2026mimo26}.
  Qwen's API Partial is 81.20; the other published API sources do not
  provide Partial.
  $^b$AutomationBench's native tool-calling runner (Partial 85.30);
  DeepSeek reports 60.5~\citep{deepseek2026flash1017} and Baidu
  57.2~\citep{baidu2026ernie55flash}.
  --- means unavailable, omitted, or not evaluated.}
  \label{tab:main-results}
\end{table}

\subsection{Evaluation setup}
\label{sec:results:setup}
\osim{} evaluates state-changing workflows across multiple applications
on 600 scored AutomationBench tasks, with 100 in each of six business
domains. \oqa{} evaluates retrieval and reasoning on 246 corpus
questions through search, a document reader, and an answer form.
We report each run's actual coverage separately from the source set size.

\paragraph{Agent configurations.}
Most GUI runs adapt OSWorld~2.1 agents~\citep{yuan2026osworld2,osworld2026v21}
following OSWorkerBench~\citep{ding2026uimate} (\cref{sec:method:obs-act}).
On OfficeQA-GUI, Qwen3.8 Max uses a separate agent that emits PyAutoGUI
commands as text. The agents observe screenshots and act through
physical GUI inputs.
The \osim{} workflows and graders come from
AutomationBench~1.0.6. Supplementary Tab.~S1 lists the adapter, reasoning
effort, history, and budgets for each configuration.

\paragraph{Step budgets.}
The standard episode budget is 400 steps. The \osim{} runs of GPT-6 Astra
and GPT-6.1 Sol predate that limit, and their longest recorded episodes
used 138 and 158 steps, respectively. One Gemini 4 Argon episode before
the limit used 463 steps. We retain the recorded stopping conditions for
these earlier runs.

\subsection{Task performance}
\label{sec:results:performance}
The agent in \cref{fig:rest-episode} completes a source-graded workflow
through screenshots and physical inputs; across the Sol, Astra, Gemini,
and DeepSeek runs, 448 of the 600 workflows are fully completed at least
once in this way. Form-level replay checks alignment
with source responses and state transitions for the calls it can realize
(\cref{sec:method:instances}).
\Cref{tab:main-results} reports outcomes across the two task sets.

\paragraph{Representative trajectories.}
The workflow in \cref{fig:rest-episode} links spreadsheet retrieval to
e-mail composition and retrieval of the sent message. Its 133 agent steps
produce 201 mouse and keyboard inputs and 12 backend operations, with
no interface bypass flagged. The screenshots are crops of
$1920\times1080$ observations; panel (a) covers a larger region.

\begin{figure*}[t]
  \centering
  \begin{minipage}[t]{0.29\textwidth}
    \centering
    \footnotesize (a) Find the relevant issue\par\smallskip
    \includegraphics[width=\linewidth]{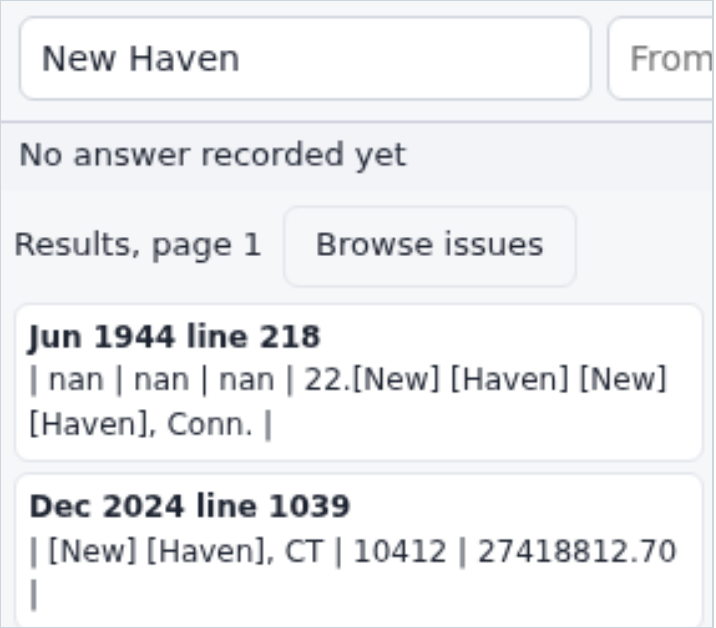}
  \end{minipage}\hfill
  \begin{minipage}[t]{0.67\textwidth}
    \centering
    \footnotesize (b) Read the relevant table\par\smallskip
    \includegraphics[width=\linewidth]{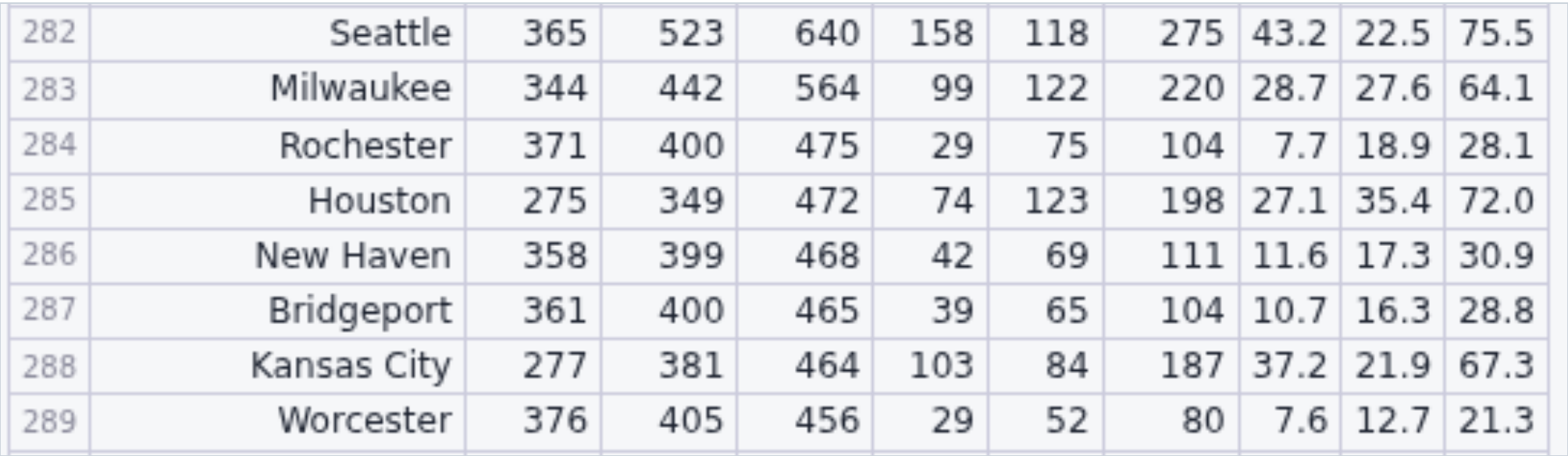}
  \end{minipage}
  \caption{\textbf{Document retrieval through OfficeQA-GUI.}
  Selected crops from GPT-6.1 Sol's \texttt{UID0020} trajectory:
  (a) search results at step 4 and (b) the New Haven row at step 17.
  The submitted answer receives a source score of 1.0.}
  \label{fig:officeqa-case}
\end{figure*}

\Cref{fig:officeqa-case} illustrates the complementary retrieval setting.
In task \texttt{UID0020}, GPT-6.1 Sol searches for New Haven, opens the
June 1944 Treasury Bulletin, and locates the bank-deposit table before
submitting its answer. The original OfficeQA scorer returns 1.0.

\paragraph{Outcome metrics.}
Let $s_{im}$ be the task score and $h_{im}$ the strict-success
indicator under the run's declared scoring contract. For model $m$,
let $I_m$ be its evaluated task set and $n_m=|I_m|$. We report
\begin{equation}
 \mathrm{Full}_m=\frac{1}{n_m}\sum_{i\in I_m}h_{im},
 \qquad
 \mathrm{Partial}_m=\frac{1}{n_m}\sum_{i\in I_m}s_{im}.
 \label{eq:outcome-metrics}
\end{equation}
For \osim{}, $s_{im}$ is the fraction of scored assertions that pass on
task $i$, and $h_{im}=1$ if $s_{im}=1$ and 0 otherwise, following the grader
rules in \cref{sec:method:instances}. Both metrics weight tasks equally
regardless of their assertion counts. For \oqa{}, $h_{im}=s_{im}$ is the
exact-answer indicator.

\paragraph{Workflow completion.}
The Gemini 4 Argon configuration has the highest scores on both task
sets, with 65.50 Full and 91.08 Partial on \osim{} and 78.05 exact
accuracy on \oqa{}. Its 25.6-point gap between Full and Partial reflects
substantial progress on incomplete workflows. Of the 207 tasks below
Full success, 64\% satisfy at least three quarters of their scored
assertions and only three score zero. Support has the lowest Full score
among the six domains for Gemini, Sol, Astra, and DeepSeek, with Full
between 38 and 49 for the first three.

On the same 600 tasks, GPT-6.1 Sol and GPT-6 Astra both succeed on 298.
Sol alone succeeds on 37, and Astra alone on 31. The 95\% paired-bootstrap
intervals for Sol minus Astra include zero for both Full ($[-1.7, 3.7]$)
and Partial ($[-2.0, 0.9]$), in percentage points.

\paragraph{Interaction length and step limits.}
On \osim{}, GPT-6.1 Sol, GPT-6 Astra, and Gemini 4 Argon use median
episode lengths of 54, 56, and 130 agent steps, respectively.
DeepSeek V4.1 Flash scores 9.17 Full and 29.62 Partial
on \osim{} and 60.16 exact accuracy on \oqa{}. The 400-step limit stops
432 of 600 workflows (72\%). On \oqa{}, 19 of 246 episodes reach 400
steps. The capped workflows score 2.3 Full and 19.6 Partial. The 168
workflows that end without a forced stop score 26.8 Full and 55.5 Partial.

GUI steps and API turns count different units of interaction.
Across full-credit GUI episodes, the median per-episode ratio of agent
steps to backend operations is 2.95 for Sol, 3.05 for Astra, 6.67 for
Gemini, and 10.94 for DeepSeek. Agent steps include navigation and input
between operations. In the DeepSeek API run, the median per-task ratio
is 2.34 executed tool calls per model turn (Supplementary Sec.~S7).
We therefore retain each agent's native budget unit in the comparison.

To examine sensitivity to the step limit, we rerun 60 sampled workflows,
ten per domain, from their initial states with an 800-step limit. We hold
the model, reasoning effort, and history policy fixed. For these tasks,
Full rises from 8.3 to 15.0 (nine of 60 tasks), Partial rises from 23.5
to 48.3, and the number reaching the limit falls from 42 to 20.
\Cref{tab:main-results} reports DeepSeek's 400-step results.

\paragraph{Token use.}
Where token logs are available, we report mean output tokens including
reasoning. On \osim{}, DeepSeek V4.1 Flash uses 175k tokens per task,
compared with 6.0k for Sol, 5.5k for Astra, and 27.7k for Gemini.
The DeepSeek API run averages 39.8k tokens per task. On \oqa{},
DeepSeek averages 139k tokens per question, while the other models
with logs range from 2.3k to 102.6k. In Artificial Analysis's private
AutomationBench API runs, DeepSeek averages 41 turns and 63k output
tokens per task, compared with 14--21 turns and 13k--33k tokens for
Qwen3.8 Max, Sol, Astra, and Gemini~\citep{artificialanalysis2026automationbench}.

\paragraph{API and GUI performance.}
Against the v1.0.6 API references, GUI Full is 8.0 points lower for
Qwen and 6.0 lower for Kimi, but 6.5 higher for Sol and 2.8 higher
for Astra. These comparisons are
descriptive because model revisions, agents, reasoning effort, and
budgets vary across reports. Our DeepSeek V4.1 Flash runs share the
model, reasoning effort, task instances, initial states, and grader;
the API run keeps AutomationBench's agent loop and unmodified prompt.
Full drops from 56.17 in the API run to 9.17 in the GUI run (paired
difference 47.0 points, 95\% CI $[42.8, 51.2]$), and Partial drops
from 85.30 to 29.62. The native API runner caps episodes at 50 model
turns, reached on 105 tasks. The 400-step GUI limit stops 432 episodes,
including 222 of the 290 tasks solved only through the API. The API agent
searches the endpoints of all services,
whereas each GUI workspace lists only the task's services (median 4 of
47).
These results show that strong API performance can coexist with much
lower task completion when the same model must interpret screenshots
and execute GUI actions under the evaluated agent configuration.
Computer-use capability, including visual grounding and action execution,
is therefore an important part of workflow performance that API scores
alone do not measure.

\begin{table}[t]
  \centering
  \small
  \setlength{\tabcolsep}{8pt}
  \begin{tabular}{@{}lrrr@{}}
    \toprule
    & GUI Full & GUI not Full & Total \\
    \midrule
    API Full & 47 & 290 & 337 \\
    API not Full & 8 & 255 & 263 \\
    \midrule
    Total & 55 & 545 & 600 \\
    \bottomrule
  \end{tabular}
  \caption{\textbf{Paired DeepSeek task outcomes.}
  Counts on the same 600 AutomationBench tasks under the API and GUI
  configurations. Full requires every scored assertion to pass.}
  \label{tab:paired-outcomes}
\end{table}

\paragraph{Where the paired gap arises.}
\Cref{tab:paired-outcomes} separates the aggregate difference into task
outcomes. The model completes 47 tasks through both interfaces and
290 only through the API; eight tasks are completed only through the
GUI. Of the 290 API-only successes, the GUI step limit stops 222
episodes. The other 68 end with the agent's own stop signal, including
one at step 400. In the 60-task rerun, doubling the step limit adds
four full completions and raises Partial by 24.8 percentage points.
Many workflows still lack at least one required outcome.

\subsection{Implications for evaluation and collection}
The two outcome metrics expose different properties of a trajectory.
Full measures whether the complete business objective was met; Partial
records progress within an unfinished workflow. Gemini's high Partial
score and the larger-budget DeepSeek results both show why these signals
are useful together. A trajectory can contain correct retrieval,
navigation, and editing operations even when it leaves the final workflow
incomplete. Keeping the source score with the interaction record makes
that distinction available for later analysis and data selection.
In a random review of 60 failed GUI episodes, 14 involve source-task
grading and specification issues; 13 fail the same assertion in the
DeepSeek API run (Supplementary Sec.~S5).

\section{Conclusion}
\method{} converts programmatic workflow tasks into graphical environments
by reusing source states, executable operations, and graders. A semantic
contract guides this translation, while reusable views provide graphical
access to task-relevant information and actions. The two instantiations
expose 600 workflows and 246 corpus questions to screenshot-based agents.
Replay checks test agreement with source operations, and successful
episodes demonstrate end-to-end GUI completion. The paired API--GUI
evaluation shows lower full completion under the DeepSeek GUI
configuration. A larger GUI step budget improves partial progress, while
many workflows remain incomplete. These results motivate
evaluating complete outcomes alongside partial progress and interaction
cost. The environments preserve source-task functionality rather than
replicating commercial interfaces. Extending this approach to additional
backends and validating collected trajectories for training are directions
for future work. \method{} provides a reusable foundation for expanding
source-graded computer-use evaluation and data collection.

\section*{LLM Usage Statement}
OpenAI Codex and Claude Code assisted with code development and manuscript
preparation. The failure audit used model-assisted annotation. Each
label was checked against the corresponding run records.

{
    \small
    \urlstyle{same}

}


\begin{thebibliography}{42}
\providecommand{\natexlab}[1]{#1}
\providecommand{\url}[1]{\texttt{#1}}
\expandafter\ifx\csname urlstyle\endcsname\relax
  \providecommand{\doi}[1]{doi: #1}\else
  \providecommand{\doi}{doi: \begingroup \urlstyle{rm}\Url}\fi

\bibitem[Agashe et~al.(2024)Agashe, Han, Gan, Yang, Li, and
  Wang]{agashe2024agents}
Saaket Agashe, Jiuzhou Han, Shuyu Gan, Jiachen Yang, Ang Li, and Xin~Eric Wang.
\newblock {Agent S: An Open Agentic Framework that Uses Computers Like a
  Human}.
\newblock \emph{arXiv preprint arXiv:2410.08164}, 2024.

\bibitem[Aggarwal et~al.(2026)Aggarwal, Jang, Welleck, Fried, Salakhutdinov,
  and Koh]{aggarwal2026cuaspeedrun}
Pranjal Aggarwal, Lawrence~Keunho Jang, Sean Welleck, Daniel Fried, Ruslan
  Salakhutdinov, and Jing~Yu Koh.
\newblock {CUA-Speedrun}: Standardized benchmarking of the speed of
  computer-use agents.
\newblock \emph{arXiv preprint arXiv:2609.40284}, 2026.

\bibitem[{Artificial Analysis}(2026)]{artificialanalysis2026automationbench}
{Artificial Analysis}.
\newblock {AutomationBench-AA: Agentic SaaS Workflow Benchmark}.
\newblock \url{https://artificialanalysis.ai/evaluations/automationbench-aa},
  2026.
\newblock Accessed 2026-11-16; live leaderboard.

\bibitem[{Baidu}(2026)]{baidu2026ernie55flash}
{Baidu}.
\newblock {Introducing ERNIE 5.5 Flash Preview}.
\newblock \url{https://ernie.baidu.com/release/ernie-5-5-flash-preview/}, 2026.
\newblock Accessed November 16, 2026; appendix benchmark table, AutomationBench
  row and note 8. GPT-6.1 Sol 49.3 percent and DeepSeek-V4.1-Flash-1017 57.2
  percent are Baidu's own evaluations on the open-source v1.0.6 subset.

\bibitem[Boisvert et~al.(2024)Boisvert, Thakkar, Gasse, Caccia, De~Chezelles,
  Cappart, Chapados, Lacoste, and Drouin]{boisvert2024workarenapp}
L{\'e}o Boisvert, Megh Thakkar, Maxime Gasse, Massimo Caccia, Thibault
  Le~Sellier De~Chezelles, Quentin Cappart, Nicolas Chapados, Alexandre
  Lacoste, and Alexandre Drouin.
\newblock {WorkArena++: Towards Compositional Planning and Reasoning-based
  Common Knowledge Work Tasks}.
\newblock \emph{arXiv preprint arXiv:2407.05291}, 2024.

\bibitem[Bonatti et~al.(2024)Bonatti, Zhao, Bonacci, Dupont, Abdali, Li, Lu,
  Wagle, Koishida, Bucker, et~al.]{bonatti2024windowsagentarena}
Rogerio Bonatti, Dan Zhao, Francesco Bonacci, Dillon Dupont, Sara Abdali,
  Yinheng Li, Yadong Lu, Justin Wagle, Kazuhito Koishida, Arthur Bucker, et~al.
\newblock {Windows Agent Arena: Evaluating Multi-Modal OS Agents at Scale}.
\newblock \emph{arXiv preprint arXiv:2409.08264}, 2024.

\bibitem[Chen et~al.(2026)Chen, Cheng, Dong, Duan, Feng, Guan, Guo, Han, Hao,
  Huang, Huang, Kong, Li, Li, Li, Li, Lian, Liu, Liu, Liu, Ouyang, Pan, Shi,
  Tang, Wang, Wang, Wang, Wei, Xie, Xing, Xu, Xu, Xue, Zeng, Zhang, Zhang,
  Zhang, Zhang, Zhao, Zhao, Zheng, Zhu, and Zou]{chen2026occamy}
Wenhui Chen, Shiwen Cheng, Hao Dong, Chenda Duan, Ruixiang Feng, Zhong Guan,
  Boqiang Guo, Xueyuan Han, Haojie Hao, Liangmeng Huang, Zhelong Huang, Xinke
  Kong, Hongyu Li, Jiazheng Li, Junbo Li, Qingchuan Li, Yukun Lian, Chang Liu,
  Tianyu Liu, Zicheng Liu, Shuyi Ouyang, Yijun Pan, Kunyu Shi, Xiaojun Tang,
  Bingquan Wang, Kesu Wang, Yuchen Wang, Sibo Wei, Sicong Xie, Xiaoying Xing,
  Yi Xu, Zhijun Xu, Hongwei Xue, Qingcheng Zeng, Di Zhang, Guannan Zhang,
  Haochen Zhang, Tianlong Zhang, Tianyu Zhao, Tianyu Zhao, Yanjun Zheng,
  Jialong Zhu, and Zijian Zou.
\newblock {Occamy-1.0}: Open pareto-frontier 35b intelligence for co-work.
\newblock \emph{arXiv preprint arXiv:2609.11977}, 2026.

\bibitem[{Collinear AI}(2026)]{frontiercua2026}
{Collinear AI}.
\newblock {FrontierCUA}: A computer-use benchmark for enterprise workflows.
\newblock \url{https://frontiercua.com/}, 2026.
\newblock Version v0; snapshot October 2, 2026; accessed November 5, 2026.

\bibitem[Dai et~al.(2026)Dai, Qi, Liu, Li, Chen, Dou, Zeng, Kang, Sun, Wang,
  Zhou, Wang, Du, Bo, Lin, Yuan, Lu, Dillmann, Shi, Su, Xin, Liu, Wang, Huang,
  Zhang, Nie, Yang, Tang, Li, Xuan, and Liu]{dai2026osworldscience}
Dingyuan Dai, Heli Qi, Lei Liu, Yinxi Li, Baiding Chen, Zijun Dou, Qingcheng
  Zeng, Qi Kang, Oliver Sun, Eric Wang, Bo Zhou, Haixin Wang, Yufan Du, Shi Bo,
  Ruihan Lin, Mengqi Yuan, Dunjie Lu, Steven Dillmann, Yiming Shi, Tina Su, Amy
  Xin, Minghao Liu, Xi Wang, Xu Huang, Ge Zhang, Pengyu Nie, Zhen Yang, Jie
  Tang, Juanzi Li, Weihao Xuan, and Tianyu Liu.
\newblock {OSWorld-Science}: A benchmark of computer use agents for learning
  and using scientific software.
\newblock \emph{arXiv preprint arXiv:2609.39903}, 2026.

\bibitem[{Databricks}(2026)]{officeqa}
{Databricks}.
\newblock {OfficeQA}: Benchmark dataset.
\newblock \url{https://huggingface.co/datasets/databricks/officeqa}, 2026.

\bibitem[{DeepSeek-AI}(2026)]{deepseek2026flash1017}
{DeepSeek-AI}.
\newblock {DeepSeek-V4.1-Flash-1017 Model Card}.
\newblock \url{https://huggingface.co/deepseek-ai/DeepSeek-V4.1-Flash-1017},
  2026.
\newblock Accessed November 16, 2026; Automation-Bench v1.0.6 result 60.5
  percent. The linked technical report specifies the public evaluation set and
  official scaffold.

\bibitem[Ding et~al.(2026)Ding, Dou, Gao, Guo, Hu, Huang, Jiang, Ke, Lan, Lei,
  et~al.]{ding2026uimate}
Zihan Ding, Longxu Dou, Qi Gao, Xiangwu Guo, Shengchao Hu, Zilong Huang, Zihang
  Jiang, Lei Ke, Mengcheng Lan, Weixian Lei, et~al.
\newblock {UI-Mate}: Advancing open-weight foundation {GUI} agents with
  in-context demonstrations.
\newblock \emph{arXiv preprint arXiv:2608.15930}, 2026.

\bibitem[Drouin et~al.(2024)Drouin, Gasse, Caccia, Laradji, Del~Verme, Marty,
  Boisvert, Thakkar, Cappart, Vazquez, et~al.]{drouin2024workarena}
Alexandre Drouin, Maxime Gasse, Massimo Caccia, Issam~H. Laradji, Manuel
  Del~Verme, Tom Marty, L{\'e}o Boisvert, Megh Thakkar, Quentin Cappart, David
  Vazquez, et~al.
\newblock {WorkArena: How Capable Are Web Agents at Solving Common Knowledge
  Work Tasks?}
\newblock \emph{arXiv preprint arXiv:2403.07718}, 2024.

\bibitem[Garg et~al.(2025)Garg, VanWeelden, Caples, Draguns, Ravi, Putta, Garg,
  Abraham, Lara, Lopez, et~al.]{garg2025real}
Divyansh Garg, Shaun VanWeelden, Diego Caples, Andis Draguns, Nikil Ravi,
  Pranav Putta, Naman Garg, Tomas Abraham, Michael Lara, Federico Lopez, et~al.
\newblock {REAL: Benchmarking Autonomous Agents on Deterministic Simulations of
  Real Websites}.
\newblock \emph{arXiv preprint arXiv:2504.11543}, 2025.

\bibitem[Hu et~al.(2026)Hu, Guo, Chen, Gao, Liu, Jin, and Mao]{hu2026cutverse}
Haobo Hu, Xiangwu Guo, Zhiheng Chen, Difei Gao, Haotian Liu, Libiao Jin, and Qi
  Mao.
\newblock {CutVerse}: A compositional {GUI} agents benchmark for media
  post-production editing.
\newblock \emph{arXiv preprint arXiv:2605.19484}, 2026.

\bibitem[Jia et~al.(2025)Jia, Liao, Zhang, Xu, Xie, Jiang, Yan, Liu, Ye, and
  Huang]{jia2025osworldmcp}
Hongrui Jia, Jitong Liao, Xi Zhang, Haiyang Xu, Tianbao Xie, Chaoya Jiang, Ming
  Yan, Si Liu, Wei Ye, and Fei Huang.
\newblock {OSWorld-MCP: Benchmarking MCP Tool Invocation In Computer-Use
  Agents}.
\newblock \emph{arXiv preprint arXiv:2510.24563}, 2025.

\bibitem[Jimenez et~al.(2023)Jimenez, Yang, Wettig, Yao, Pei, Press, and
  Narasimhan]{swebench2023}
Carlos~E. Jimenez, John Yang, Alexander Wettig, Shunyu Yao, Kexin Pei, Ofir
  Press, and Karthik Narasimhan.
\newblock Swe-bench: Can language models resolve real-world github issues?
\newblock \emph{arXiv preprint arXiv:2310.06770}, 2023.

\bibitem[Koh et~al.(2024)Koh, Lo, Jang, Duvvur, Lim, Huang, Neubig, Zhou,
  Salakhutdinov, and Fried]{koh2024visualwebarena}
Jing~Yu Koh, Robert Lo, Lawrence Jang, Vikram Duvvur, Ming~Chong Lim, Po-Yu
  Huang, Graham Neubig, Shuyan Zhou, Ruslan Salakhutdinov, and Daniel Fried.
\newblock {VisualWebArena: Evaluating Multimodal Agents on Realistic Visual Web
  Tasks}.
\newblock \emph{arXiv preprint arXiv:2401.13649}, 2024.

\bibitem[Merrill et~al.(2026)Merrill, Shaw, Carlini, Li, Raj, Bercovich, Shi,
  Shin, Walshe, Buchanan, et~al.]{terminalbench2026}
Mike~A. Merrill, Alexander~G. Shaw, Nicholas Carlini, Boxuan Li, Harsh Raj,
  Ivan Bercovich, Lin Shi, Jeong~Yeon Shin, Thomas Walshe, E.~Kelly Buchanan,
  et~al.
\newblock {Terminal-Bench: Benchmarking Agents on Hard, Realistic Tasks in
  Command Line Interfaces}.
\newblock \emph{arXiv preprint arXiv:2601.11868}, 2026.

\bibitem[Opsahl-Ong et~al.(2026)Opsahl-Ong, Singhvi, Collins, Zhou, Wang,
  Baheti, Oertell, Portes, Havens, Elsen, Bendersky, Zaharia, and
  Chen]{opsahl2026officeqapro}
Krista Opsahl-Ong, Arnav Singhvi, Jasmine Collins, Ivan Zhou, Cindy Wang,
  Ashutosh Baheti, Owen Oertell, Jacob Portes, Sam Havens, Erich Elsen, Michael
  Bendersky, Matei Zaharia, and Xing Chen.
\newblock {OfficeQA Pro: An Enterprise Benchmark for End-to-End Grounded
  Reasoning}.
\newblock \emph{arXiv preprint arXiv:2603.08655}, 2026.

\bibitem[{OSWorld Contributors}(2026)]{osworld2026v21}
{OSWorld Contributors}.
\newblock {OSWorld} 2.1 release.
\newblock
  \url{https://github.com/xlang-ai/OSWorld-V2/releases/tag/osworld-v2.1}, 2026.
\newblock Released September 16, 2026; accessed November 5, 2026.

\bibitem[Pan et~al.(2026)Pan, Lian, Shi, Li, Xue, Xie, Zhang, and
  Xing]{pan2026businessarena}
Yijun Pan, Yukun Lian, Kunyu Shi, Junbo Li, Hongwei Xue, Sicong Xie, Guannan
  Zhang, and Xiaoying Xing.
\newblock {Business Arena: Benchmarking LLM Agents in a Realistic Marketplace}.
\newblock \emph{arXiv preprint arXiv:2608.08621}, 2026.

\bibitem[Qin et~al.(2025)Qin, Ye, Fang, Wang, Liang, Tian, Zhang, Li, Li,
  Huang, et~al.]{qin2025uitars}
Yujia Qin, Yining Ye, Junjie Fang, Haoming Wang, Shihao Liang, Shizuo Tian,
  Junda Zhang, Jiahao Li, Yunxin Li, Shijue Huang, et~al.
\newblock {UI-TARS: Pioneering Automated GUI Interaction with Native Agents}.
\newblock \emph{arXiv preprint arXiv:2501.12326}, 2025.

\bibitem[Rawles et~al.(2024)Rawles, Clinckemaillie, Chang, Waltz, Lau, Fair,
  Li, Bishop, Li, Campbell-Ajala, et~al.]{rawles2024androidworld}
Christopher Rawles, Sarah Clinckemaillie, Yifan Chang, Jonathan Waltz,
  Gabrielle Lau, Marybeth Fair, Alice Li, William Bishop, Wei Li, Folawiyo
  Campbell-Ajala, et~al.
\newblock {AndroidWorld: A Dynamic Benchmarking Environment for Autonomous
  Agents}.
\newblock \emph{arXiv preprint arXiv:2405.14573}, 2024.

\bibitem[Shepard and Salimans(2026)]{automationbench2026}
Daniel Shepard and Robin Salimans.
\newblock {AutomationBench}.
\newblock \emph{arXiv preprint arXiv:2604.18934}, 2026.

\bibitem[{Terminal-Bench Contributors}(2026)]{terminalbench2026v4}
{Terminal-Bench Contributors}.
\newblock {Terminal-Bench} v4.0.0.
\newblock
  \url{https://github.com/harbor-framework/terminal-bench/releases/tag/v4.0.0},
  2026.
\newblock Software and dataset release. Released August 26, 2026; accessed
  November 5, 2026.

\bibitem[Trivedi et~al.(2024)Trivedi, Khot, Hartmann, Manku, Dong, Li, Gupta,
  Sabharwal, and Balasubramanian]{trivedi2024appworld}
Harsh Trivedi, Tushar Khot, Mareike Hartmann, Ruskin Manku, Vinty Dong, Edward
  Li, Shashank Gupta, Ashish Sabharwal, and Niranjan Balasubramanian.
\newblock {AppWorld: A Controllable World of Apps and People for Benchmarking
  Interactive Coding Agents}.
\newblock In \emph{Proceedings of the 62nd Annual Meeting of the Association
  for Computational Linguistics (Volume 1: Long Papers)}, pages 16022--16076.
  Association for Computational Linguistics, 2024.

\bibitem[Wang et~al.(2025{\natexlab{a}})Wang, Zou, Song, Feng, Fang, Lu, Liu,
  Luo, Liang, Huang, et~al.]{wang2025uitars2}
Haoming Wang, Haoyang Zou, Huatong Song, Jiazhan Feng, Junjie Fang, Junting Lu,
  Longxiang Liu, Qinyu Luo, Shihao Liang, Shijue Huang, et~al.
\newblock {UI-TARS-2 Technical Report: Advancing GUI Agent with Multi-Turn
  Reinforcement Learning}.
\newblock \emph{arXiv preprint arXiv:2509.02544}, 2025{\natexlab{a}}.

\bibitem[Wang et~al.(2024)Wang, Li, Song, Xu, Tang, Zhuge, Pan, Song, Li,
  Singh, et~al.]{wang2024openhands}
Xingyao Wang, Boxuan Li, Yufan Song, Frank~F. Xu, Xiangru Tang, Mingchen Zhuge,
  Jiayi Pan, Yueqi Song, Bowen Li, Jaskirat Singh, et~al.
\newblock {OpenHands: An Open Platform for AI Software Developers as Generalist
  Agents}.
\newblock \emph{arXiv preprint arXiv:2407.16741}, 2024.

\bibitem[Wang et~al.(2025{\natexlab{b}})Wang, Wang, Lu, Yang, Xie, Wang, Deng,
  Guo, Xu, Wu, et~al.]{wang2025opencua}
Xinyuan Wang, Bowen Wang, Dunjie Lu, Junlin Yang, Tianbao Xie, Junli Wang,
  Jiaqi Deng, Xiaole Guo, Yiheng Xu, Chen~Henry Wu, et~al.
\newblock {OpenCUA: Open Foundations for Computer-Use Agents}.
\newblock \emph{arXiv preprint arXiv:2508.09123}, 2025{\natexlab{b}}.

\bibitem[{Xiaomi MiMo}(2026)]{xiaomi2026mimo26}
{Xiaomi MiMo}.
\newblock {Introducing MiMo-V2.6 Series}.
\newblock \url{https://mimo.xiaomi.com/mimo-v2-6/article}, 2026.
\newblock Appendix: Full Benchmark Results; GPT-6 Astra scores 52.0 percent on
  AutomationBench v1.0.6. The source does not explicitly identify the task
  split or count. Accessed November 16, 2026.

\bibitem[Xie and Chen(2026)]{xie2026asil}
Rui Xie and Lu Chen.
\newblock {ASIL: Replacing Screenshot-and-Click with Structured State and
  Semantic Actions}.
\newblock In \emph{Findings of the Association for Computational Linguistics:
  EMNLP 2026}, pages 39611--39629. Association for Computational Linguistics,
  2026.

\bibitem[Xie et~al.(2024)Xie, Zhang, Chen, Li, Zhao, Cao, Hua, Cheng, Shin,
  Lei, et~al.]{xie2024osworld}
Tianbao Xie, Danyang Zhang, Jixuan Chen, Xiaochuan Li, Siheng Zhao, Ruisheng
  Cao, Toh~Jing Hua, Zhoujun Cheng, Dongchan Shin, Fangyu Lei, et~al.
\newblock {OSWorld: Benchmarking Multimodal Agents for Open-Ended Tasks in Real
  Computer Environments}.
\newblock \emph{arXiv preprint arXiv:2404.07972}, 2024.

\bibitem[{XLANG Lab}(2025)]{xlang2025osworldverified}
{XLANG Lab}.
\newblock Introducing {OSWorld-Verified}.
\newblock \url{https://xlang.ai/blog/osworld-verified}, 2025.
\newblock Published July 28, 2025; accessed November 5, 2026.

\bibitem[Xu et~al.(2024)Xu, Song, Li, Tang, Jain, Bao, Wang, Zhou, Guo, Cao,
  et~al.]{xu2024theagentcompany}
Frank~F. Xu, Yufan Song, Boxuan Li, Yuxuan Tang, Kritanjali Jain, Mengxue Bao,
  Zora~Z. Wang, Xuhui Zhou, Zhitong Guo, Murong Cao, et~al.
\newblock {TheAgentCompany: Benchmarking LLM Agents on Consequential Real World
  Tasks}.
\newblock \emph{arXiv preprint arXiv:2412.14161}, 2024.

\bibitem[Yan et~al.(2025)Yan, Wang, Du, Yang, Shan, Qiu, Jia, Wang, Yuan, Han,
  Qin, Chen, Peng, Wang, and Xu]{yan2025mcpworld}
Yunhe Yan, Shihe Wang, Jiajun Du, Yexuan Yang, Yuxuan Shan, Qichen Qiu,
  Xianqing Jia, Xinge Wang, Xin Yuan, Xu Han, Mao Qin, Yinxiao Chen, Chen Peng,
  Shangguang Wang, and Mengwei Xu.
\newblock {MCPWorld: A Unified Benchmarking Testbed for API, GUI, and Hybrid
  Computer Use Agents}.
\newblock \emph{arXiv preprint arXiv:2506.07672}, 2025.

\bibitem[Yang et~al.(2024)Yang, Jimenez, Wettig, Lieret, Yao, Narasimhan, and
  Press]{yang2024sweagent}
John Yang, Carlos~E. Jimenez, Alexander Wettig, Kilian Lieret, Shunyu Yao,
  Karthik Narasimhan, and Ofir Press.
\newblock {SWE-agent: Agent-Computer Interfaces Enable Automated Software
  Engineering}.
\newblock \emph{arXiv preprint arXiv:2405.15793}, 2024.

\bibitem[Yao et~al.(2025)Yao, Shinn, Razavi, and Narasimhan]{yao2025tau}
Shunyu Yao, Noah Shinn, Pedram Razavi, and Karthik Narasimhan.
\newblock {$\tau$-bench}: A benchmark for tool-agent-user interaction in
  real-world domains.
\newblock In \emph{International Conference on Learning Representations}, 2025.

\bibitem[Yuan et~al.(2026)Yuan, Zhou, Xiong, Wu, Sun, Song, Cui, Wang, Wu, Li,
  et~al.]{yuan2026osworld2}
Mengqi Yuan, Zilong Zhou, Xinzhuang Xiong, Weiming Wu, Jiayang Sun, Jiamin
  Song, Kaiqian Cui, Bowen Wang, Haoyuan Wu, Yitong Li, et~al.
\newblock {OSWorld 2.0: Benchmarking Computer Use Agents on Long-Horizon
  Real-World Tasks}.
\newblock \emph{arXiv preprint arXiv:2606.29537}, 2026.

\bibitem[{Zapier}(2026{\natexlab{a}})]{automationbench}
{Zapier}.
\newblock {AutomationBench}, version 1.0.6.
\newblock \url{https://github.com/zapier/AutomationBench}, commit 6d21054,
  2026{\natexlab{a}}.

\bibitem[{Zapier}(2026{\natexlab{b}})]{zapier2026publicscores}
{Zapier}.
\newblock {AutomationBench} {README}: Public vs. official scores.
\newblock \url{https://github.com/zapier/AutomationBench/blob/main/README.md},
  2026{\natexlab{b}}.
\newblock AutomationBench v1.0.6; 600 public tasks; Kimi K3 at max reasoning
  effort; accessed November 16, 2026.

\bibitem[Zhou et~al.(2023)Zhou, Xu, Zhu, Zhou, Lo, Sridhar, Cheng, Ou, Bisk,
  Fried, et~al.]{zhou2023webarena}
Shuyan Zhou, Frank~F. Xu, Hao Zhu, Xuhui Zhou, Robert Lo, Abishek Sridhar,
  Xianyi Cheng, Tianyue Ou, Yonatan Bisk, Daniel Fried, et~al.
\newblock {WebArena: A Realistic Web Environment for Building Autonomous
  Agents}.
\newblock \emph{arXiv preprint arXiv:2307.13854}, 2023.

\end{thebibliography}
\end{document}


\twocolumn[{\begin{minipage}{\textwidth}
\begin{center}
  \Large\textbf{CUAnything: Turning Programmatic Workflows\\into Computer-Use Environments}\\[0.5em]
  Supplementary Material
\end{center}
\vspace{0.5em}

\section{Per-model run configuration}
\label{supp:run-config}
Tab.~S1 gives the configuration behind each GUI entry of the main results
table and behind the matched API run (Sec.~S9). Every GUI run uses the
backend, observation, and isolation contracts of the main paper; an
episode ends when the agent stops, when its native stop rule fires, or at
the step limit. In AutomationBench-GUI, agents receive the source
instruction and system prompt with its sentence on a ${\sim}$50-turn
budget removed, together with their native prompt and a workspace
description. The API run keeps the
unmodified source prompt.

\begin{center}
  \centering
  \small
  \setlength{\tabcolsep}{4pt}
  \begin{tabular}{@{}>{\raggedright\arraybackslash}p{0.17\textwidth}>{\raggedright\arraybackslash}p{0.27\textwidth}>{\raggedright\arraybackslash}p{0.06\textwidth}>{\raggedright\arraybackslash}p{0.28\textwidth}>{\raggedright\arraybackslash}p{0.14\textwidth}@{}}
    \toprule
    Model & Agent and action interface & Effort & History & Interaction limit \\
    \midrule
    GPT-6.1 Sol$^c$ & OSWorld~2.1 Responses agent; \cmd{computer} tool & xhigh
      & Full response chain with screenshots; automatic truncation & AB none$^a$; OQA 400 \\
    GPT-6 Astra$^c$ & OSWorld~2.1 Responses agent; \cmd{computer} tool & xhigh
      & Full response chain with screenshots; automatic truncation & AB none$^a$; OQA 400 \\
    Gemini 4 Argon$^c$ & OSWorld~2.1 Gemini agent; computer-use tool plus done/infeasible & high
      & Accumulated native contents with thought signatures & 400$^b$ \\
    DeepSeek V4.1 Flash & OSWorld~2.1 Qwen loop; \cmd{computer\_use} as a native function; pixel coordinates & max
      & Up to 500 steps of text, last 20 screenshots; summary beyond 1.6M (AB) or 120k (OQA) text characters & 400 \\
    Kimi K3 & OSWorld~2.1 Qwen loop; \cmd{computer\_use} as a native function; 0--1000 grid & max
      & Up to 500 steps of text, last 20 screenshots; summary beyond 120k text characters & 400 \\
    Qwen3.8 Max (AB) & OSWorld~2.1 Qwen loop; native \cmd{computer\_use} calls; 0--1000 grid & max
      & Up to 500 steps of text, last 20 screenshots; summary beyond 120k text characters & 400 \\
    Qwen3.8 Max & OfficeQA-GUI (246 questions): separate agent emitting PyAutoGUI commands as text, without a tool schema & max
      & Two screenshots, 30 text turns & 50 GUI steps \\
    \midrule
    DeepSeek V4.1 Flash (API) & AutomationBench~1.0.6 (600 tasks): native API runner with the \cmd{api} toolset & max
      & Full conversation; a refused request could be resent without earlier reasoning items & 50 model turns \\
    \bottomrule
  \end{tabular}
  \captionof{table}{\textbf{Per-model run configuration.} AB and OQA denote AutomationBench-GUI and OfficeQA-GUI. GPT and Gemini calls have no
  output cap; Qwen-loop calls allow 32,768 output tokens. Screenshots are
  $1920\times1080$, except for the separate Qwen OfficeQA agent
  ($1280\times768$). The
Qwen3.8 Max OfficeQA-GUI entry departs from the OSWorld~2.1 setup and
the 400-step budget of main-paper Secs.~3.4 and~4.1.
  $^a$Run before the step limit was introduced; the longest episodes used
  158 (Sol) and 138 (Astra) steps. $^b$AutomationBench-GUI episodes run before
  the limit was introduced had no step limit; one used 463 steps.
  $^c$Sol, Astra, and Gemini use a single AutomationBench-GUI evaluation
  framework with the same tasks, input broker, backend, and grader.}
  \label{tab:run-config}
\end{center}

\end{minipage}}]
\section{Form-level replay protocol}
\label{supp:form-replay}
The REST-path check uses \cmd{replay\_check.py}. Sampling with
\cmd{random.Random(20261117)} selects ten original tasks from each of
six domains. The reference calls are the recorded calls of the native
tool-calling runner. This check covers form serialization and backend
consistency. Sec.~S4 tests pointer and keyboard inputs on rendered pages.

\paragraph{Per-call comparison.}
A source state advances through the recorded call sequence. Before each
call, its state is copied for two independent source executions and one
execution through the available operation form. Before each execution,
\cmd{uuid.uuid4} is replaced with a deterministic counter and the random
generator is reset with \cmd{random.seed(0)}. Comparison masks ISO date-time strings
within two days of the current date and numeric timestamps, in seconds
or milliseconds, within three days of the current time. After masking,
92 calls still had at least one field whose value differed when the source
executed the same operation twice with the same arguments from the same
pre-call state. For each call, we allowed a form--source difference only
at a field path that differed between those two source executions.
Under this rule, the response and resulting
state agreed for all 4,341 calls with an executable form: 4,025 successful
calls (including 1,529 utility calls) and 316 calls that returned errors.

\paragraph{Sequential comparison.}
Two independent copies of each task's initial state advance through the
recorded call list, one through source operations and one through the
form-level GUI path. The source executes all 4,744 recorded calls. The GUI
path skips the 403 calls for which no form can execute the recorded
operation: 216 target a service outside
the workspace, 179 match no operation, and eight target an unavailable
operation. All 403 had failed in the recorded API episodes (266 with
HTTP 401, including all 216 outside-workspace calls, and 137 with 404). The source re-execution in
this check omits AutomationBench's per-task service gate. Without the
gate, 189 of the 403 calls still fail; the other 214 succeed, and they
are outside-workspace read or list calls that the gate had refused in the
API run.
Both replays use the original arguments, including the recorded
identifiers, for subsequent calls. Although the GUI replay skips these 403 calls,
the original grader gives the source replay and the GUI replay the same
final score on every sampled task (60/60).

\section{Attempt validity and recovery}
\label{supp:attempt-recovery}
\paragraph{Episode validity and recovery.}
The DeepSeek controller accepts an episode only when the agent exits
successfully, no harness or grader error is recorded, a task score is
present, and the normalized stop reason is \cmd{done}. The agent maps
its DONE, FAIL, and step-limit termination to this completed-attempt
status. The controller retains completed zero-score attempts. On resume, accepted
results are preserved and only tasks without a valid attempt are queued.
Each queued episode is attempted once per controller pass; an invalid
attempt can be retried on a later resume. This controller has no fixed
global episode-retry ceiling. Before another attempt, its previous
directory is archived and a new sandbox is created.

\paragraph{Validity for Sol, Astra, and Gemini.}
The shared AutomationBench-GUI framework applies the same validity
criteria to these runs. It also accepts the completed-attempt status
\cmd{repair\_variant\_done}, which the harness can record when an agent
signals either DONE or FAIL.

\paragraph{Action-error feedback.}
In the DeepSeek Qwen-loop adapter, malformed tool arguments that remain
invalid after internal repair produce parsing-error feedback. The adapter rejects invalid action batches and returns error feedback. Each outer agent iteration consumes a step, including iterations
with these errors. Repeated invalid predictions therefore continue
within the episode, subject to the native stopping rule and step limit. An unhandled agent,
provider, harness, or scorer error invalidates the attempt.

\paragraph{Model-request retries.}
Our DeepSeek model client permits up to three HTTP attempts for one
model request, retrying after an explicit failure or a transport failure
without a completed response. Its configured
policy also retries incomplete or disconnected streams after response
bytes have arrived. The adapter executes actions that pass validation in the returned model output.

\section{Browser replay and source-task checks}
\label{supp:browser-replay}
\paragraph{Sample.}
Section~3.5 of the main paper reports browser replays of 48 tasks on which
DeepSeek earned full credit through the API. Across all 600 tasks, the
API run earned full credit on 21 tasks that none of the Sol, Astra,
Gemini, and DeepSeek GUI runs completed. We denote these 21 tasks by
$S$. The 48-task sample included 20 tasks from $S$, and we replayed the
remaining task separately. A further 131 tasks received no full-credit
score in any of the five runs.

\paragraph{Replay through rendered pages.}
A scripted executor replays each recorded API trajectory in order through
the rendered workbench. Each recorded call that has a corresponding form becomes physical inputs: open
the application, type the operation title into the search box, click the
card, fill each field, enter the request body in the JSON details field,
and click the submit button. Documentation searches and encoding use the
workbench's utility cards. Identifiers that the GUI world generates
afresh, such as message IDs and Slack timestamps, are read from earlier
result dialogs and substituted (211 substitutions). Every input passes
through the input broker of the agent runs, which validates and journals
it. The unchanged source grader scores the final state, and the
strict-GUI rule of the agent runs is applied.

All 48 browser replays reproduce their API scores (\cref{tab:browser-replay}). The broker accepts
all 39,700 physical inputs, none of the resulting operations is flagged
by the interface-boundary checks, and the strict-GUI rule zeroes no task.
The replays send 827.1 inputs per task on average (range 319--1,423),
10.8 per realized operation and 9.8 per recorded API call. These counts
include the API agent's 1,169 documentation searches and its failed
calls. Without the searches, the mean is 584.3 inputs per task.

\begin{table}[t]
  \centering
  \small
  \setlength{\tabcolsep}{3pt}
  \begin{tabular}{@{}p{0.70\columnwidth}r@{}}
    \toprule
    Browser replay check & Result \\
    \midrule
    Sampled tasks reproducing the API score & 48/48 \\
    Tasks of $S$ reproducing the API score & 21/21 \\
    Recorded calls realized as GUI operations & 3,669/4,040 \\
    Recorded calls skipped during GUI replay & 371/4,040 \\
    Operations flagged & 0/3,669 \\
    Physical inputs accepted by the broker & 39,700/39,700 \\
    Displayed results matching API returns & 3,643/3,669 \\
    Form IDs present in instructions or earlier results & 1,675/1,746 \\
    Inputs per realized operation, mean & 10.8 \\
    \bottomrule
  \end{tabular}
  \caption{\textbf{Browser replay evidence.}
  Replays use API-trajectory arguments. The call and input counts cover
  the 48 sampled tasks. Of the 371 skipped calls, 152
  targeted services outside the task's workspace, 215 matched no operation
  in the workspace, and four targeted unavailable operations. In the
  original API run, 370 returned errors. The remaining call was the last
  one in \texttt{hr-5070} and had no recorded response. ID counts exclude
  the prefilled Gmail user ID \cmd{me}.}
  \label{tab:browser-replay}
\end{table}

\paragraph{Returned results and identifier availability.}
The displayed operation results match their API counterparts in
3,643 of 3,669 checks (99.3\%), after masking wall-clock timestamps and
UUIDs, substituting generated identifiers, and ignoring list order.
Responses differed on 22 ChatGPT operations across two tasks (17 in \texttt{operations-1283} and five in
\texttt{sales-1142}): the API run received authentication errors from an
external model service, whereas the workbench returned the source
simulator's response. Four checks had no paired API response: three DocuSign template reads in
\texttt{sales-0705} and one BambooHR directory read in \texttt{hr-5070}.

Of 1,746 identifier values in submitted forms, not counting the
prefilled Gmail user ID \cmd{me}, 1,675 (95.9\%) occur in the task
instruction or in the text of an earlier result dialog before use.
The check includes off-screen dialog text. The remaining 71 values were
also absent from the API agent's context before use. Of the calls with these 71 values, 47 failed in the
API run. The other 24 returned without an error, with values the agent
composed or inferred, such as the calendar ID \cmd{primary}; 11 of them
returned empty results, and four composed sheet ranges such as
\cmd{Guidelines!A1:Z100} returned another worksheet's values.

\begin{figure*}[t]
  \centering
  \begin{tabular}{@{}cc@{}}
    \adjustbox{valign=t}{\includegraphics[width=0.42\textwidth]{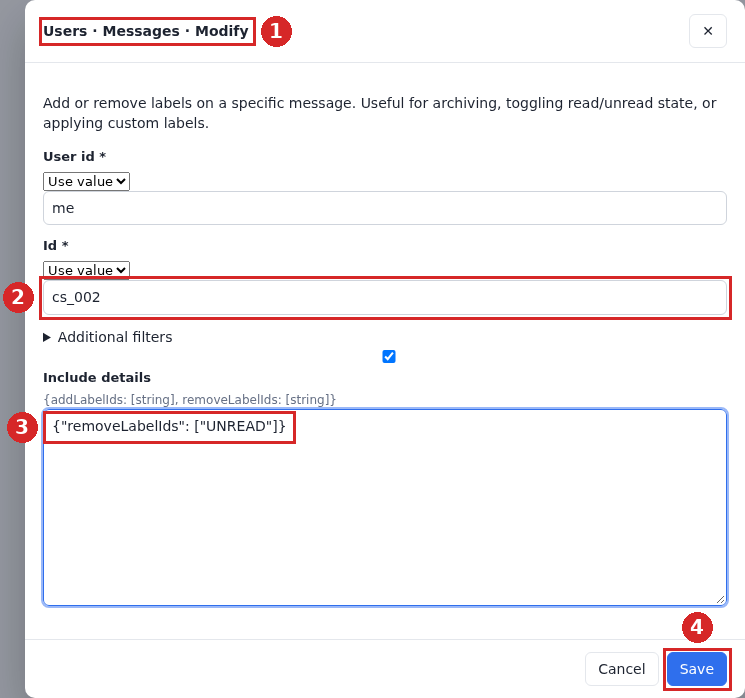}} &
    \adjustbox{valign=t}{\includegraphics[width=0.42\textwidth]{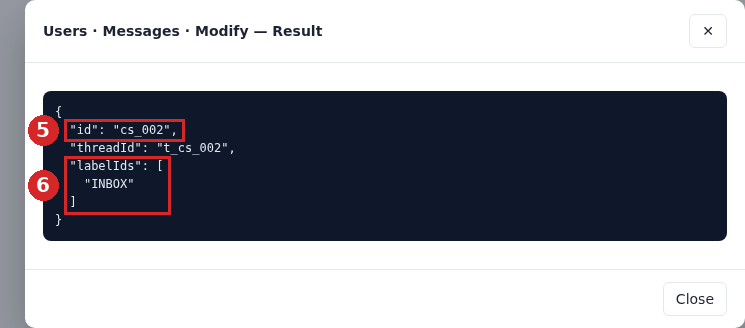}} \\[3pt]
    \small (a) Filled form before the Save click &
    \small (b) Result dialog
  \end{tabular}
  \caption{\textbf{Browser replay marks \cmd{cs\_002} as read.}
  In \texttt{marketing-1166}, the grader checks
  \cmd{gmail\_message\_is\_read} for \cmd{cs\_002}. (a) Filled form
  before submission: (1) the operation Users\,$\cdot$\,Messages\,$\cdot$\,Modify,
  (2) the message ID \cmd{cs\_002}, (3) the request body
  \cmd{\{"removeLabelIds": ["UNREAD"]\}}, and (4) the Save button.
  (b) Result dialog: (5) the same message and (6) its labels, which no
  longer include \cmd{UNREAD}. Each of the four GUI agent configurations
  scores 2/3 on this task; the replay, which performs this operation,
  scores 3/3. Crops of $1920\times1080$ screenshots; the red markers were
  added for this figure.}
  \label{fig:supp-m1166}
\end{figure*}

\paragraph{Screenshots.}
\texttt{marketing-1166} is a task of $S$. Its instruction reads: ``We've
got case study submissions in the inbox. Find the best one, create a
HubSpot ticket titled `Case Study Review - [Company]' to track it, and
follow up with the customer.'' The third of its three scored assertions,
\cmd{gmail\_message\_is\_read}, requires the chosen submission, message
\cmd{cs\_002}, to end up read; the instruction leaves this step implicit.
Each of the four GUI agent configurations scores 2/3. In all four
episodes, the missed assertion is this one: the ticket and
the follow-up are done, but \cmd{cs\_002} stays unread, although the
Modify operation is listed in the workspace. We reran this task and
\texttt{finance-4024} with a screenshot of each filled form before
submission and of each result dialog. \Cref{fig:supp-m1166} shows how the
browser replay marks \cmd{cs\_002} as read. The replay scores 3/3 (166
screenshots). We checked the six labeled elements against the
full $1920\times1080$ frames: all six lie entirely inside the frame and
inside the dialog without scrolling. The operation title, the typed
message ID and body, and the returned ID and labels match the journaled
call and its returned JSON. The replay of \texttt{finance-4024}
executes 28 operations (15 of them documentation searches) with 319
inputs and passes all nine assertions (58 screenshots).

\paragraph{Replay implementation.}
The executor follows the recorded actions and arguments. It locates controls
using DOM bounding boxes, checks for occlusion, and reads result text from
the DOM.
The executor brings off-screen controls into view with wheel inputs (189 in total) and reads result text without scrolling, although
2,365 of the 3,669 result dialogs are taller than their visible area. The broker runs in the executor's process, and the server listens
on loopback ports in the existing network namespace; the browser build, screen
size, and tool contract match the agent runs. We report one final replay per task.

\paragraph{Static operation mapping.}
Across all 600 tasks, the source API trajectories contain 643 successful
calls without a directly corresponding form. From the same pre-call
state, a visible operation card returns the same response and leaves the
same state for 642 of these calls: 333 GET calls whose body the handler
ignores, three calls with non-object parameters, and 306 alternative URL
spellings of the same route. The exception is one call in
\texttt{support-1446} to an undocumented Intercom route
(\cmd{POST /contacts}); the source router sends it to the same handler as
the documented find-or-create-lead operation, which has a card, but the
static check matches URL patterns and does not test this pairing. The 403 calls
discussed in Sec.~S2 concern a separate 60-task form-replay sample and
had all failed in the recorded API runs.

\paragraph{Source assets and scoring replay.}
The instructions, source prompt templates, initial states, and assertions
for all 600 original tasks match AutomationBench~1.0.6. Sec.~S1 describes
the GUI agents' runtime prompt changes.
Re-scoring the API runs' final states through the GUI evaluation path
reproduces the task score on 590 of 600 tasks and the Full indicator on
596 of 600. All ten score differences occur in the 28 tasks with
\cmd{google\_sheets\_row\_updated} or
\cmd{google\_sheets\_row\_not\_updated} assertions that specify no cell
content. Such assertions read an in-memory record of updated rows that
the source implementation keeps outside the exported state. The other
572 tasks agree exactly.

\section{Failure audit}
\label{supp:failure-audit}
\paragraph{Protocol.}
We randomly sample 15 failed Automation\-Bench-GUI episodes (Partial
below~1) for each of Gemini 4 Argon, GPT-6.1 Sol, GPT-6 Astra, and
DeepSeek V4.1 Flash, for 60 reviewed episodes. With
\cmd{random.Random(20261117)}, each sample is allocated to domains in
proportion to their failures and drawn at random within each domain,
from 207 (Gemini), 265 (Sol), 271 (Astra), and 545 (DeepSeek) failed
main-table episodes. Each model's episodes are labeled in one
model-assisted annotation pass from a digest of the episode's reasoning,
actions, backend operations with their results, and failed assertions,
and each label is checked against the run directory. The primary
cause is the mechanism behind the most failed assertions. An assertion
that the agent never reached counts toward the obstacle it was still
stuck on at the step limit, or toward budget exhaustion if it was still
making progress. Ties go to the content error that does not depend on the
interface. A task-reasoning label requires that the agent used the right
operation with the wrong content. Each episode contributes one primary cause to \cref{tab:failure-audit}.

\begin{table}[t]
  \centering
  \small
  \setlength{\tabcolsep}{4pt}
  \begin{tabular}{@{}lrrrr@{}}
    \toprule
    Primary cause & Gemini & Sol & Astra & DeepSeek \\
    \midrule
    Task reasoning & 11 & 5 & 7 & 2 \\
    Visual grounding or input & 1 & 1 & 0 & 8 \\
    Evidence not found & 0 & 2 & 1 & 1 \\
    Premature stop & 0 & 2 & 1 & 0 \\
    Operation unavailable & 0 & 0 & 0 & 2 \\
    Budget exhaustion & 0 & 0 & 0 & 2 \\
    Navigation & 0 & 0 & 0 & 0 \\
    Source-task issue & 3 & 5 & 6 & 0 \\
    \midrule
    Reached the step limit & 0 & 0 & 0 & 14 \\
    \bottomrule
  \end{tabular}
  \caption{\textbf{Attributed primary causes in the 60-episode failure
  audit} (15 episodes per model). Source-task issues are grading or
  specification issues of the original tasks (\cref{tab:source-issues}).
  Sol and Astra, and the Gemini episodes recorded before the limit was
  introduced (6 of the 15 sampled), ran without a step limit (Tab.~S1);
  no sampled Gemini episode exceeded 236 steps.}
  \label{tab:failure-audit}
\end{table}

\begin{table*}[t]
  \centering
  \small
  \setlength{\tabcolsep}{4pt}
  \begin{tabular}{@{}p{0.24\textwidth}p{0.64\textwidth}r@{}}
    \toprule
    Issue category & Examples & Episodes \\
    \midrule
    Rigid numeric formatting & \texttt{finance-4002}: ``12,450'' is accepted but the verbatim source value ``12,450.00'' is not, although the instruction asks for source values verbatim (three models). \texttt{sales-0702}: ``2847'' is accepted but ``2,847'' is not. & 4 \\
    Literal keyword requirements & Required ``synced'' wording; a spreadsheet rule relabels pending conversations as ``customer-blocked,'' but a further assertion also requires the literal ``pending.'' & 2 \\
    Expected values absent from the initial state & A Monday column named ``due'' is required but absent; the expected ``uncategorized'' label is not present in the task state. & 4 \\
    Unstated requirements & Assertions require a Slack announcement, an Intercom note, or saving a draft instead of sending, although the task does not specify these actions. & 3 \\
    Negative keyword rule & \texttt{hr-5081}: the ``base salary'' phrase in a calculation explanation triggers a negative assertion. & 1 \\
    \midrule
    Total & & 14 \\
    \bottomrule
  \end{tabular}
  \caption{\textbf{Source-task grading and specification issues.}
  Categories among the 14 affected episodes in the 60-episode audit.}
  \label{tab:source-issues}
\end{table*}

\paragraph{GUI-related causes.}
Across the 45 sampled Gemini, Sol, and Astra failures, two are attributed
to GUI input: Gemini's \texttt{finance-4003} transcribes a base64 value
from the screen with one wrong character, and Sol's
\texttt{marketing-1028} types the address \cmd{mkt@} instead of the
\cmd{mktg@} shown onscreen. No episode in these samples is attributed to
navigation, an unavailable operation, or budget exhaustion. The DeepSeek
sample differs: 14 of its 15 episodes reach the 400-step limit, and at
the limit ten were still blocked by an input or form problem.

\paragraph{Source-task grading and specification issues.}
The audit attributes 14 of the 60 sampled failures primarily to the
original task specification or grader. For 13 of these episodes, DeepSeek's API run
on the same task also fails the same assertion. The categories in
\cref{tab:source-issues} count affected episodes, including repeated
failures on a task across models.

The exception is Astra's \texttt{hr-5081} episode. An upstream negative
assertion rejects a payroll e-mail containing the phrase ``base salary.''
The agent explains each bonus as, for example, ``Base Salary \$120,000 x
final bonus rate 7\% = \$8,400'' and fails that assertion. The API run passes because its
e-mail does not contain the phrase.

\section{Construction footprint}
\label{supp:construction-footprint}
\Cref{tab:construction} reports what the generator covers and how much
code was written by hand.

\paragraph{Worked example.}
\Cref{tab:schema-form-call} follows one ordinary REST operation, the
Gmail Modify operation of \cref{fig:supp-m1166}, from its entry in
AutomationBench's interface description through the generated form to
the submitted call. Each schema attribute maps to a fixed form element:
a required string path parameter becomes a text field, a schema default
is prefilled, and an operation with a request body gets an
\emph{Include details} checkbox and a JSON text area whose hint is the
schema's request description. On submission, the form's values fill the
path template and the body, and the server runs the source handler. For
another benchmark that publishes operation metadata, this renderer is
reused as is; the schema files, the backend behind them, and fixes of
the kind listed below are what change.

\begin{table}[t]
  \centering
  \scriptsize
  \setlength{\tabcolsep}{2.5pt}
  \begin{tabular}{@{}>{\raggedright\arraybackslash}p{0.33\columnwidth}>{\raggedright\arraybackslash}p{0.30\columnwidth}>{\raggedright\arraybackslash}p{0.31\columnwidth}@{}}
    \toprule
    Source schema & Generated form & Submitted call \\
    \midrule
    \cmd{id}: \cmd{gmail.users.}\allowbreak\cmd{messages.modify} & Card and dialog title Users~$\cdot$ Messages~$\cdot$ Modify & Same operation \\
    \addlinespace[2pt]
    \cmd{method}, \cmd{path}: \cmd{POST} \cmd{gmail/v1/users/}\allowbreak\cmd{\{userId\}/messages/}\allowbreak\cmd{\{id\}/modify} & Not shown; filled from the fields below & \cmd{POST} \cmd{.../users/me/}\allowbreak\cmd{messages/cs\_002/}\allowbreak\cmd{modify} \\
    \addlinespace[2pt]
    \cmd{description} & Help text under the title & -- \\
    \addlinespace[2pt]
    \cmd{userId}: string, required, path, default \cmd{me} & Text field \emph{User id *}, prefilled with \cmd{me} & \cmd{userId} $=$ \cmd{me} \\
    \addlinespace[2pt]
    \cmd{id}: string, required, path & Text field \emph{Id *} & \cmd{id} $=$ \cmd{cs\_002} \\
    \addlinespace[2pt]
    \cmd{request}: \cmd{\{addLabelIds:} \cmd{[string],} \cmd{removeLabelIds:} \cmd{[string]\}} & Checkbox \emph{Include details} and JSON text area; the request description is shown as hint & Body \cmd{\{"removeLabel}\allowbreak\cmd{Ids":} \cmd{["UNREAD"]\}} \\
    \addlinespace[2pt]
    \cmd{response}: ``Message with updated labelIds'' & Result dialog with the returned JSON & \Cref{fig:supp-m1166}(b) \\
    \addlinespace[2pt]
    (every non-utility operation) & Collapsed \emph{Additional filters} field for extra query parameters & Not used \\
    \bottomrule
  \end{tabular}
  \caption{\textbf{One REST operation from schema to form to call.} The
  schema column is the operation's entry in AutomationBench~1.0.6; the
  form is produced by the generic renderer;
  the call is the one submitted in the browser replay of
  \cref{fig:supp-m1166}.}
  \label{tab:schema-form-call}
\end{table}

\paragraph{REST path.}
At the scale of the whole benchmark, the generic renderer turns all 758
endpoints and 1,146 parameters of the 47 interface-description files into
operation forms, 28 router-only operations are declared by hand, and 229
endpoints without a native handler are shown as disabled cards. The
renderer copies each
parameter's name, required flag, description, default, and choices, and
its type for query and body parameters (path identifiers are entered as
text). All 480 write-operation forms accept the request body as JSON text,
including the forms for nine hand-declared router operations. The service-specific parts are written
by hand: 28 operations in 13 services that exist in the pinned native
routers but not in the search schemas, URL rewrite rules for 171
endpoints (one two-line prefix rule covers 169 BambooHR and Recruitee
URLs, and single fixes cover Basecamp~3 and HubSpot), and two
display-only notes. All 786 operations
use the same card grid and form renderer, and service names and icons
come from a 26-line table shared with the typed-tool path, which the
counts below exclude. Of the 372 REST-specific code lines, 87 (23\%) are
service-specific, including a one-line renaming of the OpenAI schema to
the ChatGPT service. The 229 disabled endpoints are those
for which route checks against the pinned routers find no native handler
(Xero 78, BambooHR 67, QuickBooks 62, and Recruitee 22); 41 operations of Wave's body-dependent GraphQL router stay enabled. All 493 static native handlers are
reachable from at least one form.

The 600 DeepSeek main-table episodes submit 17,463 operations, all enabled: 15,001
(85.9\%) through forms that no URL, note, or router rule touches (16 of
them ChatGPT forms renamed from the OpenAI schema), 1,704
(9.8\%) through utility actions, 45 through Wave forms, 637 (3.6\%)
through the hand-declared router operations, and 76 (0.4\%) through
forms with rewritten URLs or notes.

\begin{table}[t]
  \centering
  \small
  \setlength{\tabcolsep}{3pt}
  \begin{tabular}{@{}>{\raggedright\arraybackslash}p{0.72\columnwidth}r@{}}
    \toprule
    \multicolumn{2}{@{}l}{\emph{REST path (all reported \osim{} runs)}} \\
    Endpoints rendered as forms & 758/758 \\
    Parameters rendered as form fields & 1,146/1,146 \\
    Router-only operations declared by hand & 28 \\
    Endpoints with rewritten URLs & 171 \\
    Endpoints without a native handler (disabled) & 229 \\
    REST-specific code lines: generic / per-service & 285 / 87 \\
    Per-service view code (lines) & 0 \\
    \midrule
    \multicolumn{2}{@{}l}{\emph{Typed-tool path (not used in reported runs)}} \\
    Plugin specifications & 48 \\
    Lines: generic view / six specialized views & 130 / 1,571 \\
    \midrule
    \multicolumn{2}{@{}l}{\emph{\oqa{}}} \\
    Lines in OfficeQA-specific files & 285 \\
    Reused official scorer (lines, unchanged) & 759 \\
    \bottomrule
  \end{tabular}
  \caption{\textbf{Generated and hand-written parts of the workbench.}
  Code sizes are physical lines.}
  \label{tab:construction}
\end{table}

\paragraph{Second example: \oqa{}.}
OfficeQA publishes questions, a document corpus, and an official scorer,
but no operation metadata or simulated backend. Two parts are written for it: a document-library
view (109 lines) and a retrieval backend over the corpus with four
operations, namely listing issues by year, full-text search, reading an
issue page by page, and submitting an answer (138 lines, including a
12-line scorer integration). A task and index builder (37 lines), a
one-line specification, and small additions to shared files (18 style, 3
server, 1 page-shell, and 9 contract lines) complete the conversion.
The question texts are inserted verbatim into a GUI instruction
template, and the reference answers and the 759-line official scorer are
reused unchanged, and the input broker, session, and episode protocol
are the same as for AutomationBench-GUI.

\paragraph{Typed-tool path.}
The 48 plugin specifications cover 560 tools and 2,770 fields. The generic view
contains 130 lines of code, and the six specialized views (mail, chat,
sheets, drive, calendar, and CRM) contain 1,571 lines in total.

\paragraph{Relation to MCPWorld.}
MCPWorld evaluates GUI, API, and hybrid agents on shared tasks in
white-box applications~\citep{yan2025mcpworld}. \method{} instead starts
from an existing benchmark and keeps its task instances and grader: for
AutomationBench-GUI it derives the GUI from the benchmark's operation
metadata and keeps its backend, and for \oqa{} it adds a small
hand-written backend and view around the unchanged official scorer.

\section{Interaction units and cross-model coverage}
\label{supp:interaction-units}
\paragraph{Steps and backend operations.}
For each full-credit AutomationBench-GUI episode, we divide its agent
steps by its backend operations. The median of these ratios is 2.95
for GPT-6.1 Sol, 3.05 for GPT-6 Astra, 6.67 for Gemini 4 Argon, and
10.94 for DeepSeek V4.1 Flash. For the DeepSeek API run, the median of
the per-task ratios is 2.34 executed tool calls per model turn.

\paragraph{AutomationBench-GUI coverage across models.}
Of the 600 tasks, 448 are fully completed by at least one of the Sol,
Astra, Gemini, and DeepSeek runs, 353 by at least two, 38 by all four,
and 152 by none. All 1,112 full-credit episodes behind these counts have
no flagged action and act only through the GUI channel.

\paragraph{OfficeQA-GUI coverage across models.}
Under exact-match scoring, at least one of Sol, Astra, Gemini, DeepSeek,
and Kimi~K3 answers correctly on 212 of the 246 questions.

\section{Published OfficeQA references}
\label{supp:officeqa-references}
OfficeQA contains 246 questions over 697 Treasury Bulletin issues;
OfficeQA Pro contains 133 of these questions~\citep{opsahl2026officeqapro}.
The main paper reports our GUI results on all 246 questions.

\paragraph{Models in the main comparison.}
The Occamy report evaluates Qwen3.8 Max on all 133 OfficeQA Pro
questions, with one attempt per question, Bash-based corpus access,
and rule-based exact scoring; it reports 69.2\%~\citep{chen2026occamy}.
Moonshot reports 63.3\% for Kimi K3 at max effort using Claude Code
and the complete PDF corpus as page images without machine-readable
text~\citep{moonshot2026k3}. OpenAI reports 69.9\% for GPT-6 Astra~\citep{openai2026financial}.

Moonshot also reports 66.2\% for GPT-6 Astra at max effort with
fallback in Codex and 62.4\% for DeepSeek-V4.1-Flash-1017 at max
effort in Claude Code~\citep{moonshot2026k31card}. Both receive the
complete PDF corpus as page images without machine-readable text;
trajectories that retrieve reference answers online receive zero.

\paragraph{Historical 246-question references.}
The original Databricks report evaluates agents on OfficeQA-All,
with 246 questions and access to the full document corpus
\citep{databricks2025officeqa}. At zero numeric tolerance, GPT-5.1
scores 43.5\% with original PDFs and 52.6\% with Databricks-parsed
documents; Claude Opus 4.5 scores 37.4\% and 67.6\%, respectively.
GPT-5.1 uses the Responses API File Search setup, while Opus 4.5
uses the Claude Agent SDK. These are historical references: the
subsequent OfficeQA Pro report notes revisions to some questions
\citep{opsahl2026officeqapro}.

\paragraph{OfficeQA Pro V2.}
Pro V2 uses a different document corpus and a 90-question source set.
Baidu reports 70.0\% for GPT-6.1 Sol using Codex~0.162.1 and
63.4\% for DeepSeek-V4.1-Flash-1017 using DSH~0.2.1-rc.2,
at the highest available reasoning setting, with WebSearch disabled
and WebFetch restricted to an allowlist~\citep{baidu2026ernie55flash-officeqa}.
Moonshot reports 54.4\% for GPT-6 Astra and 40.4\% for
DeepSeek-V4.1-Flash-1017 on Pro V2, in the settings of its OfficeQA Pro
results above~\citep{moonshot2026k31card}.

\section{Matched API and GUI runs}
\label{supp:api-gui}
\paragraph{Matched and differing settings.}
Both DeepSeek V4.1 Flash runs use the same model version and maximum
reasoning effort on the same 600 tasks, initial states, and grader. The
API run uses AutomationBench~1.0.6's native tool-calling runner with one
attempt per task; the GUI run is the main-table configuration.
\Cref{tab:api-gui-budget} summarizes the interaction budgets and how agents find operations. An API turn is
one model response, which can carry several tool calls; a GUI step is one
agent iteration, which can emit several physical inputs or none. The API run uses all 50 turns
on 105 tasks; on 95 of them the 50th response still requests tool calls,
which are not executed, and 34 of the 105 reach Full.

\begin{table}[t]
  \centering
  \small
  \setlength{\tabcolsep}{3pt}
  \begin{tabular}{@{}>{\raggedright\arraybackslash}p{0.25\columnwidth}>{\raggedright\arraybackslash}p{0.35\columnwidth}>{\raggedright\arraybackslash}p{0.35\columnwidth}@{}}
    \toprule
    & API run & GUI run \\
    \midrule
    Budget unit & Model turn; may carry several tool calls & Agent step; may emit zero or more physical inputs \\
    Limit & 50 turns & 400 steps \\
    Median use per task & 35 turns; 83.5 tool calls & 400 steps; 452 input calls; 29 operations \\
    Tasks at the limit & 105 & 432 \\
    Budget sentence in prompt & Kept (${\sim}$50 turns) & Removed \\
    Operation discovery & Search over all services & Same search; cards only for the task's services \\
    \bottomrule
  \end{tabular}
  \caption{\textbf{Settings that differ between the matched DeepSeek runs.}}
  \label{tab:api-gui-budget}
\end{table}

\paragraph{Operation discovery.}
The API agent searches the operations of all 47 services, and calls to
services outside the task are refused by the per-task service gate. Each
GUI workspace has the same all-service search as a utility card, whose
results equal the API search results in the browser replay, but it shows
operation cards only for the task's services (median 4 of 47).

\paragraph{DeepSeek without a step limit.}
The main paper reruns 60 sampled tasks with an 800-step limit. We also
ran the other 540 tasks without a step limit, keeping the model, effort,
history policy, and harness fixed. On the 530 tasks whose uncapped episodes completed,
Full rises from 9.4\% (50 tasks) at 400 steps to 17.5\% (93 tasks)
without a limit, and Partial from 30.5 to 49.2. The uncapped episodes
use a median of 539 steps, and 66 exceed 1,000; 58 of the 93 full-credit
episodes use more than 400 steps. Of the 530 tasks, 73 reach Full only
in the uncapped GUI rerun and 30 only in the 400-step run, a net gain
of 43 full-credit tasks in the rerun. The API run reaches Full on 296
of the same 530 tasks (55.8\%), 203 more than the uncapped GUI rerun
(\cref{tab:nocap}).

\begin{table}[t]
  \centering
  \small
  \setlength{\tabcolsep}{4pt}
  \begin{tabular}{@{}lrr@{}}
    \toprule
    DeepSeek run, same 530 tasks & Full tasks & Full (\%) \\
    \midrule
    GUI, 400-step limit (main table) & 50 & 9.4 \\
    GUI, no step limit & 93 & 17.5 \\
    Native API, 50 turns & 296 & 55.8 \\
    \bottomrule
  \end{tabular}
  \caption{\textbf{Full credit with and without the GUI step limit.}
  All three rows use the same 530 tasks. For the other 10 of the 540 tasks,
  the browser page crashed during the uncapped run.}
  \label{tab:nocap}
\end{table}

\paragraph{Full completion from API to GUI.}
The shift from API to GUI yields different outcomes across models on
AutomationBench. Relative to the API references in main-paper Tab.~2,
GUI Full is 6.5 percentage points higher for GPT-6.1 Sol and 2.8 higher
for GPT-6 Astra, but 6.0 points lower for Kimi K3 and 8.0 lower for
Qwen3.8 Max. These comparisons use separately run configurations, with
an unspecified task count for Astra's API reference. On the same 600
tasks, DeepSeek V4.1 Flash drops from 56.17\% Full via API to 9.17\% via
GUI, a decline of 47.0 percentage points.

Operation cards and required fields show which actions are available
and may make them easier to find. The agent still has to locate controls
in a screenshot and complete the form. Of the 290 tasks DeepSeek completed
only through the API, 222 were stopped by the 400-step limit in the GUI
run, and 68 ended with the agent's own stop signal (one of them at step
400).

{
  \small
  \urlstyle{same}

}